\documentclass[10pt]{article}
\usepackage[preprint]{tmlr}
\usepackage[hidelinks]{hyperref}
\usepackage{url}
\usepackage{booktabs}
\usepackage{multirow}
\usepackage{array}
\usepackage{enumitem}
\usepackage{amsmath,amssymb}
\usepackage{amsthm}
\usepackage{graphicx}
\usepackage{placeins}
\newtheorem{proposition}{Proposition}
\newcolumntype{P}[1]{>{\raggedright\arraybackslash}p{#1}}
\DeclareMathOperator*{\argmin}{arg\,min}
\newcommand{\doi}[1]{\url{https://doi.org/#1}}

\title{When Predictive Loss Misranks Models: Model Selection and the Geometry of Decision Regret in Contextual Optimization}

\author{\name Gal Neria \email galneria@mit.edu \\
      \addr Sloan School of Management, Massachusetts Institute of Technology}

\begin{document}
\maketitle
\begin{abstract}
Validation mean squared error (MSE) is a common basis for choosing among trained forecasters in contextual optimization, although equal errors can have very different decision costs. We study post-training selection and forecast averaging over a fixed pool of forecasters under covariate shift. Regret is classified by whether predictions enter the objective or the constraints and by the optimization landscape: it is locally quadratic at an interior optimum, zero within a margin at a vertex, and asymmetric in shortfall and surplus under recourse. With a fixed evaluation distribution and constant curvature $Q$, MSE ranks every pool by local quadratic regret if and only if $Q=cI$, $c>0$. For pseudo-label selection, a uniform bound $\varepsilon$ on the score error yields a $2\varepsilon$ bound on excess risk. On synthetic covering tasks, target-period MSE ranked candidates predominantly in reverse order of regret, yet historical validation MSE incurred almost no excess regret. On a covering mixed-integer linear program, however, the same rule incurred higher mean regret than a uniform draw from the pool, whereas importance weighting, pseudo-label scoring and averaging each closed roughly 90\% of the gap to the hindsight-best candidate, with no detectable paired differences. On the observed energy split, averaging was the only strategy with a paired seed interval favoring it over validation MSE.
\end{abstract}

\section{Introduction}
\label{sec:intro}

In contextual optimization pipelines, practitioners commonly select among trained predictive models using validation mean squared error (MSE) \citep{mandi2024decision,sadana2025survey}, even though equal predictive errors can carry very different operational costs. Often the candidates are already trained, for instance because retraining through an optimization solver is costly or because a single forecast pool serves multiple downstream decisions. The choice at deployment is then which model to select, or whether to average their forecasts. Under distribution shift, the lowest-MSE candidate does not necessarily minimize decision regret, i.e., the excess cost of acting on predicted rather than true parameters relative to a perfect-information benchmark.

This choice is difficult because rankings by predictive error and by regret can diverge through two channels \citep{cai2024ood,ren2024decision,wang2024covariate}. A \emph{metric} channel arises even on a fixed evaluation distribution: the downstream problem can weight error directions unevenly, remain insensitive to small perturbations within a margin, or penalize shortfall and surplus asymmetrically. A \emph{shift} channel arises when covariate shift or temporal drift changes the candidates' accuracy and ranking between historical validation and deployment, while target outcomes are unavailable at selection time. Moreover, ranking disagreement on target-period data is easily conflated with the cost of selection. A poor target-period ranking does not imply that historical validation picks a costly model, and historical validation can itself select poorly.

We address this problem by combining a theoretical characterization with experiments on fixed candidate pools. The tasks in which predictions enter the objective are shortest path, knapsack and New York City taxi assignment, the latter solved both as a bipartite matching and as a Sinkhorn transport plan. Those in which predictions enter the constraints are a covering mixed-integer linear program, synthetic covering, the newsvendor, and energy dispatch and unit commitment. Two of these tasks illustrate why the ranking and the selection cost must be kept apart. On synthetic covering, target-period MSE ranks the candidates predominantly in reverse order of regret, yet historical validation incurs almost no excess regret. On the covering mixed-integer linear program, by contrast, historical validation itself incurs higher mean regret than a uniform draw from the pool.

Our main contributions are as follows:
\begin{enumerate}[leftmargin=1.6em,itemsep=2pt]
\item \emph{When MSE ranks candidates by regret:} we classify regret by where predictions enter the problem and by its optimization landscape. On a fixed evaluation distribution with constant curvature $Q$, we show that MSE ranks every pool as local quadratic regret does if and only if $Q = cI$ for some $c > 0$ (Section~\ref{sec:regret}).
\item \emph{Ranking disagreement versus selection cost:} we separate target-period diagnostics, which are available only in hindsight, from the regret incurred by selecting on historical data (Section~\ref{sec:diagnostics}).
\item \emph{Selection and averaging under shift:} on identical splits and pools, we compare validation MSE with importance-weighted cross-validation, a world-model selector based on pseudo-labels, and forecast averaging. For pseudo-label selection, a uniform score error of $\varepsilon$ yields a $2\varepsilon$ bound on excess risk (Section~\ref{sec:selection}).
\end{enumerate}
Section~\ref{sec:related} reviews related work, Section~\ref{sec:design} specifies the experimental design, and Section~\ref{sec:conclusion} concludes. The appendices provide proofs, task generators, protocol details and supplementary analyses.

\section{Related Work}
\label{sec:related}
Decision-focused learning (DFL) aligns a model's training objective with downstream regret rather than isolated predictive error, typically through surrogate losses such as the smart predict-then-optimize loss ($\text{SPO}^+$) \citep{mandi2020smart,elmachtoub2022spo} or differentiable optimization layers \citep{donti2017task,wilder2019melding}, with recent surveys consolidating the area \citep{mandi2024decision,sadana2025survey}. The prescriptive-analytics literature likewise fits and evaluates models by downstream decision cost \citep{bertsimas2020predictive,elmachtoub2020trees}. We adopt the same criterion at a later stage, after training, when the pool of forecasters is fixed and the remaining choice is which candidate to deploy or whether to average their forecasts. Selection and averaging therefore complement DFL: they require no retraining through the solver, so they apply to an existing pool, including one built for other purposes. Post-training selection uses a score to choose a candidate. We assess both its agreement with the regret ranking and the regret of its first choice.

The closest precedent for judging trained models by their decisions is \citet{denboer2021decision}, who observe that a small statistical distance, such as a low MSE, does not imply good decisions, and propose decision-based model selection. Their procedure resamples outcomes from a fitted reference model, assumed to be correctly specified in the analysis, and scores each candidate's decision under the re-estimated reference; they establish that the resulting selection is asymptotically consistent in reward as data accumulate. We ask a complementary question rather than proposing a new selection criterion: when does a predictive score already preserve the regret ranking, and how does the answer depend on the curvature of the decision problem? The settings also differ. In their framework, the data record past decisions and outcomes in a single unknown environment, and neither observed features nor a shift in their distribution enters the formulation. In contextual optimization, by contrast, each candidate maps features to the parameters of a new decision problem, and the covariate distribution may change between training and deployment.

This possibility of shift raises the question of whether a model ranking obtained from historical data remains valid at deployment. Closest to our setting, \citet{han2024temporal} pool past observations adaptively to assess and select models under temporal shift, and \citet{ren2024decision} evaluate worst-case shift through its effect on downstream decisions, showing that it can differ from the worst case for predictive accuracy. For prediction alone, agreement between pairs of neural classifiers can estimate out-of-distribution accuracy without target labels \citep{baek2022agreement}, and the selection criterion can shape conclusions in domain generalization \citep{gulrajani2021search}.

When the conditional outcome distribution is stable, unlabeled deployment covariates can also inform selection, and we examine two ways of using them. Importance weighting retains historical outcomes and corrects their losses by the target-to-source covariate density ratio \citep{shimodaira2000covariate}, and importance-weighted cross-validation (IWCV) extends this correction to model selection \citep{sugiyama2007iwcv}. Pseudo-label scoring instead evaluates candidate decisions on the deployment covariates, with outcomes supplied by a fitted regressor. Classically, pseudo-labels serve to train a model further on labels that it generated itself \citep{lee2013pseudo}. Our \textit{world-model selector} instead takes them from a separate regressor, fitted on historical data, and uses them solely to score a fixed pool of trained candidates by decision cost, without retraining any of them. Like the approach of \citet{denboer2021decision}, it evaluates decisions under a fitted model, but its guarantee is a deterministic bound in terms of the score error (Section~\ref{sec:selection}) rather than asymptotic reward consistency. We also compare it with deploying the regressor's own predictions directly.

Whether a predictive score suffices without shift corrections depends on how the downstream optimization converts parameter errors into regret, and our geometric analysis of this question builds on established results. For smooth interior problems, learned surrogate losses include a quadratic family that reflects curvature weighting \citep{shah2024nest}. For vertex solutions, insensitivity to small perturbations is the per-instance form of a margin-type noise condition \citep{hu2022fast}, and generalization bounds for predict-then-optimize separate polyhedral from strongly convex feasible sets \citep{elbalghiti2019generalization}. For parameters that enter the constraints, classical sensitivity analysis characterizes how the optimal value responds to right-hand-side perturbations \citep{fiacco1983,boyd2004convex}. Proposition~\ref{prop:regimes} collects these regimes in a common notation, and Proposition~\ref{prop:select} gives the exact curvature condition under which MSE ranks every candidate pool as local quadratic regret does. Together, these strands frame the question of Section~\ref{sec:regret}, namely when a predictive score ranks trained models as regret does. Sections~\ref{sec:diagnostics} and~\ref{sec:selection} then examine empirically how selection fares when the two rankings differ, and what shift-aware rules and forecast averaging can add.

\section{When MSE Ranks Candidates by Regret}
\label{sec:regret}

This section first defines how prediction errors enter decisions and characterizes the resulting regret in each optimization landscape (Proposition~\ref{prop:regimes}). It then determines when MSE preserves the ranking of candidates under a local quadratic approximation (Proposition~\ref{prop:select}).

\paragraph{Setup.} Let $x \in \mathcal{X}$ be an observed feature vector (equivalently, covariate vector), and let $Y \in \mathbb{R}^d$ be the uncertain parameter of the decision problem, with conditional distribution $p(y \mid x)$. We write $\theta_0$ for the realization of $Y \mid X = x$. It is latent at decision time and plays the role of the true parameter. A candidate model maps the features to a point estimate $\hat{\theta}(x)$, written $\hat{\theta}$ when the argument is clear, with prediction error $\delta = \hat{\theta} - \theta_0$. Given a parameter $\theta$, the decision-maker solves $z^\star(\theta) = \argmin_{z \in Z(\theta)} g(z;\theta)$, which is assumed to have a unique minimizer in a neighborhood of $\theta_0$. In Section~\ref{sec:selection}, where scores average over outcomes, we denote the realized outcome by $y$.

\paragraph{Regret when predictions enter the objective.} When $\theta$ enters only the objective, the decision regret is the extra cost, under the true parameter, of acting on $\hat{\theta}$ rather than on $\theta_0$:
\begin{equation}
\label{eq:regretdef}
R(\hat{\theta}; \theta_0) = g\big(z^\star(\hat{\theta}); \theta_0\big) - g\big(z^\star(\theta_0); \theta_0\big) \;\ge\; 0.
\end{equation}

\paragraph{Regret when predictions enter the constraints.} When $\theta$ sets the right-hand side (RHS) of constraints, a plan made for $\hat{\theta}$ may be infeasible under $\theta_0$, and the system must buy recourse. Let $V(t) = \min\{g(z) : Az = t,\ z \in Z\}$ denote the value of planning for RHS $t$, let $u = (\theta_0 - \hat{\theta})_+$ and $o = (\hat{\theta} - \theta_0)_+$ denote the componentwise shortfall and surplus, and let $p_u, p_o \ge 0$ be the unit costs of emergency supply and of disposing of surplus. When the plan made for $\hat{\theta}$ yields exactly the shortfall $u$ and the surplus $o$ under $\theta_0$, its realized cost is $V(\hat{\theta}) + p_u^\top u + p_o^\top o$, and the decision regret is
\begin{equation}
\label{eq:regretrhs}
R(\hat{\theta}; \theta_0) = V(\hat{\theta}) + p_u^\top u + p_o^\top o - V(\theta_0).
\end{equation}
Unlike \eqref{eq:regretdef}, this regret is not nonnegative by construction; Proposition~\ref{prop:regimes}(3) states when it is.

\paragraph{Why equal errors have unequal costs.} MSE weighs every error direction equally, $\mathbb{E}[\|\delta\|^2]$, whereas the sensitivity of regret to $\delta$ depends on two structural properties of the downstream problem. The first is where predictions enter the formulation (the objective or the constraints), which we call the \emph{functional entry point} (FEP). The second is the \emph{optimization landscape}, i.e., whether the optimum lies at a polytope vertex or an interior point. A vertex optimum is locally insensitive to small cost perturbations, an interior optimum responds continuously according to local curvature, and a plan made for a predicted RHS of a binding constraint pays asymmetrically for shortfall and surplus. Proposition~\ref{prop:regimes} formalizes these cases, which rest on different assumptions and are not special cases of one problem class.

\begin{proposition}[The Three Regret Regimes]
\label{prop:regimes}
The regret $R$ takes one of three forms, which hold locally (Regime~1), exactly within a margin (Regime~2), and as global bounds with a local first-order form (Regime~3):
\begin{enumerate}[leftmargin=1.6em,itemsep=2pt]
\item If $\theta$ enters only the objective, $g(z;\theta)$ is twice continuously differentiable in $(z,\theta)$ and strongly convex in $z$ over a convex set $Z$, and $z^\star(\theta_0) \in \mathrm{interior}(Z)$, then $R = \tfrac12 \delta^\top Q \delta + o(\|\delta\|^2)$, where $Q = B^\top H^{-1} B \succeq 0$, $H = \nabla^2_{zz}g$, and $B = \nabla^2_{z\theta}g$, both evaluated at $(z^\star(\theta_0);\theta_0)$.
\item If $g(z;\theta) = c(\theta)^\top z$ is linear in $z$ over a fixed polytope $Z$ or a finite set $Z$ (such as binary decisions), and the optimal decision $z^\star(\theta_0)$ is unique, then there is a cost-space margin $\gamma > 0$ such that $z^\star(\hat{\theta}) = z^\star(\theta_0)$, and hence $R = 0$, whenever $\|c(\hat{\theta}) - c(\theta_0)\|_* < \gamma$. Here $\|\cdot\|_*$ is the dual norm of the norm $\|\cdot\|$ on decisions that defines $D$, the largest distance from $z^\star(\theta_0)$ to another vertex or feasible point. If $c$ is $L$-Lipschitz, this holds for all $\|\delta\| < \gamma/L$. The margin is unknown a priori. Outside this ball the optimal decision may change. Under a fixed tie-breaking rule that returns a vertex of the polytope (or a point of the finite set), $R$ is constant on each region of cost space in which the same vertex (or candidate point) is selected.
\item If $\theta$ is the RHS of equality constraints $Az = \theta$ (or of inequalities that are tight at the plan), so that the plan made for $\hat{\theta}$ has shortfall exactly $u = (\theta_0 - \hat{\theta})_+$ and surplus exactly $o = (\hat{\theta} - \theta_0)_+$ under $\theta_0$ and its regret is \eqref{eq:regretrhs}, and if $V$ is convex, then for every $\hat{\theta}$ such that $V$ is finite and subdifferentiable at both $\theta_0$ and $\hat{\theta}$ (with no small-error assumption) and all subgradients $y_0 \in \partial V(\theta_0)$, $y_1 \in \partial V(\hat{\theta})$,
\[
(p_u - y_0)^\top u + (p_o + y_0)^\top o \;\le\; R(\hat{\theta};\theta_0) \;\le\; (p_u - y_1)^\top u + (p_o + y_1)^\top o .
\]
If $V$ is differentiable at $\theta_0$ with gradient $y^\star$ (the shadow prices), then $R = (p_u - y^\star)^\top u + (p_o + y^\star)^\top o + o(\|\delta\|)$. If $-p_o \le y_0 \le p_u$ componentwise for some $y_0 \in \partial V(\theta_0)$, then $R \ge 0$ for every such $\hat{\theta}$. Without this condition $R$ may be negative, because the benchmark $V(\theta_0)$ is the cost of planning exactly for $\theta_0$, which recourse can undercut.
\end{enumerate}
\end{proposition}
\noindent\textbf{Proof Sketch.} Regime~1 combines a second-order expansion of $g(\cdot;\theta_0)$ around $z^\star(\theta_0)$, whose linear term vanishes by stationarity, with the implicit-function sensitivity $\frac{dz^\star}{d\theta} = -H^{-1}B$, which maps $\delta$ to the decision shift. Regime~2 compares finitely many points: if $z_0$ is the unique minimizer with cost gap $\Gamma > 0$, then $z_0$ remains optimal for every cost vector within $\gamma = \Gamma/D$ of $c(\theta_0)$. Regime~3 applies convexity of $V$ at $\theta_0$ for the lower bound and at $\hat{\theta}$ for the upper bound; the argument applies equally to the grid interpolant $\widetilde{V}$ that the dispatch experiments evaluate. Appendix~\ref{app:proofs} gives full derivations. \hfill $\blacksquare$

\medskip\noindent Regimes 1 and 3 restate classical sensitivity analysis \citep{fiacco1983,boyd2004convex} and Regime 2 is the per-instance form of the margin condition of \citet{hu2022fast}; we collect them in a common notation because the taxonomy rests on them. In Regime~3, the first-order weights on shortfall and surplus, $p_u - y^\star$ and $p_o + y^\star$, generally differ. Under- and over-prediction of equal size therefore carry different regret, so a slightly biased model can incur lower regret than a more accurate unbiased one, an asymmetry that MSE does not represent.

\paragraph{Ranking consistency under local quadratic regret.} We now return to Regime~1 and ask when MSE and regret order candidates alike. Let $\mathcal{M}$ be the candidate pool. For each candidate $m \in \mathcal{M}$, let $\delta_m$ be its prediction error and $\Sigma_m = \mathbb{E}[\delta_m \delta_m^\top] \succeq 0$ the second-moment matrix of that error. For a constant $Q$, the trace identity gives $\mathbb{E}[\delta_m^\top Q \delta_m] = \operatorname{tr}(Q\Sigma_m)$. The predictive loss is $\mathrm{MSE}_m = \operatorname{tr}(\Sigma_m)$, and the expected quadratic regret, i.e., the local quadratic approximation of expected regret, is $\overline{R}_m = \tfrac12 \operatorname{tr}(Q\Sigma_m)$. If $Q = 0$, every $\overline{R}_m$ is zero and all candidates tie, so this case is excluded below.

\begin{proposition}[Selection Consistency and Inversion]
\label{prop:select}
Fix an evaluation distribution and a deterministic matrix $Q \succeq 0$, $Q \neq 0$, common to all instances and candidates. Let $\mathcal{M}$ be a pool of candidate forecasting models whose errors have finite second moments.
\begin{enumerate}[leftmargin=1.6em,itemsep=2pt]
\item \textbf{Isotropic errors:} If $\Sigma_m = \sigma_m^2 I,\, \forall m \in \mathcal{M}$ (with scalar second-moment scale $\sigma_m^2 > 0$), the ranking induced by $\mathrm{MSE}_m$ is consistent with the ranking induced by $\overline{R}_m$ for any such $Q$.
\item \textbf{Isotropic landscapes:} The rankings induced by $\mathrm{MSE}_m$ and $\overline{R}_m$ are guaranteed to coincide over all positive semidefinite second-moment matrices $\{\Sigma_m \succeq 0\}$ if and only if $Q = cI$ for some scalar $c > 0$.
\item \textbf{Ranking inversion:} If $Q \neq cI$ for every $c > 0$, there exists a pair of models $(a, b)$ such that $\mathrm{MSE}_a < \mathrm{MSE}_b$ yet $\overline{R}_a > \overline{R}_b$.
\end{enumerate}
\end{proposition}
\noindent\textbf{Proof Sketch.} When the error matrices are isotropic ($\Sigma_m = \sigma_m^2 I$) or the landscape is isotropic ($Q = cI$), $\overline{R}_m = \tfrac12 \operatorname{tr}(Q\Sigma_m)$ is an increasing function of the MSE, so the two rankings agree. If $Q \neq 0$ is not a multiple of $I$, it has eigenvalues $\lambda_{\min} < \lambda_{\max}$, and two candidates whose errors lie along the corresponding eigenvectors produce an inversion in which $\mathrm{MSE}_a < \mathrm{MSE}_b$ yet $\overline{R}_a > \overline{R}_b$. See Appendix~\ref{app:proofs} for the complete construction.

\medskip\noindent\textbf{Scope.} Proposition~\ref{prop:select} concerns a single evaluation distribution, a constant $Q$, and rankings by $\overline{R}_m$; higher-order terms can reverse the actual-regret order of candidates whose values of $\overline{R}_m$ are close. With a fixed evaluation distribution and constant $Q$, anisotropic curvature can reverse the MSE ranking for expected quadratic regret. For a scalar parameter no such reversal arises, since every positive scalar $Q$ is isotropic. Under shift, the candidates' MSE order can also change between historical validation and deployment, and $\theta_0$, where $Q$, the margin $\gamma$ and the shadow prices $y^\star$ are evaluated, moves as well (Appendix~\ref{app:proofs}).

\begin{figure}[!ht]
\centering
\includegraphics{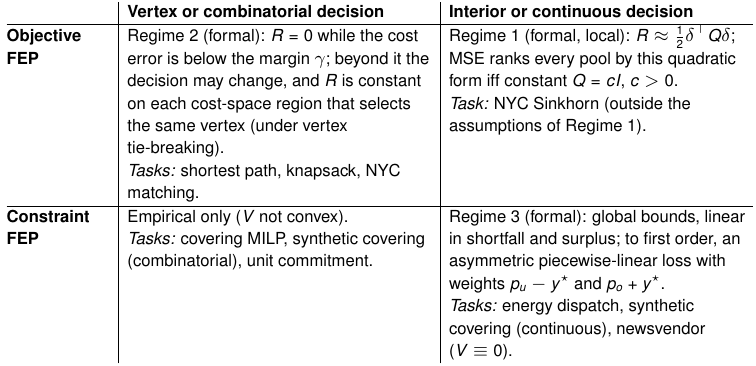}
\caption{The two-axis taxonomy. Each cell states the regret form, whether Proposition~\ref{prop:regimes} covers it, and the tasks evaluated in that cell.}\label{fig:taxonomy}
\end{figure}

\paragraph{From the taxonomy to the experiments.} The two axes, the FEP and the optimization landscape, also organize the empirical testbed (Figure~\ref{fig:taxonomy}), which places tasks in all four combinations. Shortest path, knapsack and New York City (NYC) matching fall under Regime~2, and energy dispatch, continuous synthetic covering and the newsvendor fall under Regime~3. For these tasks, Proposition~\ref{prop:regimes} describes the form of the regret, whereas how far the MSE and regret rankings disagree is an empirical question.

The remaining tasks extend the study beyond the assumptions of both propositions. The covering mixed-integer linear program (MILP), combinatorial synthetic covering and unit commitment combine the constraint FEP with discrete decisions, for which $V$ is not convex. The NYC Sinkhorn plan is an interior solution, but it is computed for an entropy-regularized cost, with a fixed number of iterations, while its regret is measured against the optimal unregularized assignment, so the linear term that stationarity removes in Regime~1 may remain. No task therefore tests Regime~1 or Proposition~\ref{prop:select} directly. The experiments instead ask whether the features that the theory identifies, namely sensitivity to the direction and the sign of an error and a change of distribution, are accompanied by ranking disagreement in practice, and what that disagreement costs.

\section{Experimental Design}
\label{sec:design}

Every candidate is fit using a squared-error objective, with the regularization stated in Appendix~\ref{app:protocol}, and its predictions are passed to a fixed downstream solver. Within each comparison, we hold the trained candidate pool and downstream solver fixed, varying only which candidate is deployed or whether forecasts are averaged. Regret is the realized cost of a candidate's decision minus a perfect-information benchmark, i.e., an optimal cost computed from the true parameter, which is common to all candidates. At the constraint FEP the realized cost includes recourse, as in \eqref{eq:regretrhs}.

\paragraph{Three uses of the data.} The comparisons differ in which data they read and when those data become available:
\begin{itemize}
\item \emph{Historical scores} read labeled source-period data and are available before deployment. When those data are held out from training, we call the score \emph{historical validation}.
\item \emph{Target-period diagnostics} compare MSE and regret rankings using deployment outcomes, so they are available only in hindsight.
\item \emph{Prospective selection rules} read only historical labels and possibly unlabeled deployment inputs. They are evaluated by the regret of the selected model on separate instances from the deployment period.
\end{itemize}

\paragraph{Tasks.} Appendices~\ref{app:controlled} and~\ref{app:protocol} give the generators, constants and solvers. For each task we state the decision, the predicted parameter, the position in Figure~\ref{fig:taxonomy} and the shift:
\begin{itemize}
\item \emph{Covering MILP:} choose the facilities that cover a demand at minimum cost, with a penalty for uncovered demand. The benchmark is the least-cost set of facilities whose capacity covers the true demand in full. Models predict the demand (constraint FEP, combinatorial), and the feature means shift. The covering pair of Section~\ref{sec:diagnostics} adds a mode in which they predict the facility costs (objective FEP).
\item \emph{Shortest path and knapsack:} choose a path or a set of items. Models predict the edge costs or the item values (objective FEP, vertex), and the feature means shift.
\item \emph{Synthetic covering:} schedule the six-unit fleet of the energy task. Models predict a generated demand (constraint FEP, continuous and combinatorial tracks, with the benchmarks of the energy task), and the mean of the informative feature shifts.
\item \emph{Newsvendor:} choose an order quantity. Models predict the demand, taken from public regression data (constraint FEP, continuous), and the evaluation records are those with the highest demand.
\item \emph{Energy:} schedule a six-unit fleet on the electricity market series \textit{elec2} \citep{harries1999splice}. Models predict the demand, which sets the power balance (constraint FEP); the continuous track is an economic dispatch and the combinatorial track a single-period unit commitment. The dispatch benchmark is the cost of planning for the true demand, as in \eqref{eq:regretrhs}; the commitment benchmark is the least realized cost over all on/off commitments, shortfall penalty included. The data drift over time.
\item \emph{NYC:} assign origins to destinations on green-taxi records. Models predict the matrix of median travel times, which weights a linear objective (objective FEP); the combinatorial track is a bipartite matching (vertex) and the continuous track a Sinkhorn plan for entropic optimal transport, computed with a fixed number of iterations (interior). The data drift over time. Two properties of these records affect how the scores are read. First, the source-period medians include training trips, so only MSE on held-out raw source trips is a validation score in the strict sense. Second, the selection and evaluation instances of Section~\ref{sec:selection} are distinct, but most evaluation cells use target-period medians that also appear in the former (Appendix~\ref{app:protocol}).
\end{itemize}

\paragraph{Candidate pool.} The standard pool contains five models: ordinary least squares (OLS), ridge regression and three multi-layer perceptrons (MLPs) of varying width and regularization. Synthetic covering replaces one MLP by a cubic ridge regression. Appendix~\ref{app:protocol} gives the settings, and Table~\ref{tab:exp_design} records, for each comparison, what is read for scoring and where regret is evaluated.

\begin{table}[t]
\centering
\footnotesize
\caption{Information, splits and denominators of each comparison. In the diagnostic rows, the target-period score and the regret are computed on the same instances; in the matched rows, scoring and evaluation instances are distinct. The denominators apply to percentage summaries only; Table~\ref{tab:matched} reports absolute regret.}
\label{tab:exp_design}
\setlength{\tabcolsep}{4pt}
\begin{tabular}{@{}P{2.6cm}P{5.2cm}P{3.9cm}P{2.7cm}r@{}}
\toprule
\textbf{Comparison} & \textbf{Scoring data} & \textbf{Evaluation of regret} & \textbf{Denominator for percentage summaries} & \textbf{Seeds} \\ \midrule
\multicolumn{5}{@{}l}{\textit{\textbf{Diagnostics} (Tables~\ref{tab:master} and~\ref{tab:pair})}}\\
Covering pair & Target: shifted instances, noisy outcomes & The same $400$ instances, at the conditional-mean parameter & Perfect-information cost; pool-mean regret & $5$ \\
Shortest path, knapsack & Historical: source draws. Target: $1\sigma$-shifted draws & The shifted draws & Pool-mean regret & $10$ \\
Synthetic covering & Historical: source draws. Target: shifted draws & The shifted draws & Pool-mean regret & $5$ \\
Newsvendor & Target: high-demand records & The same records & Pool-mean regret & $30$ \\
Energy (six units) & Historical: $40$--$50\%$ of the series. Target: $50$--$100\%$ & $50$--$100\%$ & Pool-mean regret & $5$ \\
NYC & Historical: medians of the first half of the trips, training trips included. Target: medians of the second half & Second-half medians, the same $61$ instances & Pool-mean regret & $5$ \\ \midrule
\multicolumn{5}{@{}l}{\textit{\textbf{Prospective selection} (Table~\ref{tab:matched})}}\\
Covering MILP & $400$ labeled source and $400$ unlabeled shifted instances & $400$ other shifted instances & MSE-to-hindsight gap & $30$ \\
Energy dispatch & $40$--$50\%$ labeled, $50$--$75\%$ unlabeled & $75$--$100\%$ & MSE-to-hindsight gap & $20$ \\
NYC Sinkhorn & First-half medians ($61$ instances) or held-out trips, labeled; $30$ target instances, unlabeled & The other $31$ target instances & MSE-to-hindsight gap & $5$ \\ \bottomrule
\end{tabular}
\end{table}

\paragraph{Measures.} Let $R_{\mathrm{MSE}}$, $R_{\mathrm{best}}$, $R_{\mathrm{rule}}$ and $R_{\mathrm{pool}}$ denote the regret of the lowest-MSE candidate, of the best candidate in hindsight, of the choice made by a given rule, and the mean regret of the pool. In Section~\ref{sec:selection}, $R_{\mathrm{rule}}$ also covers forecast averaging, which deploys the averaged prediction rather than one candidate. The basic quantity is the excess regret of the lowest-MSE candidate, $R_{\mathrm{MSE}} - R_{\mathrm{best}}$, in the cost units of the task. We report four measures:
\begin{itemize}
\item \emph{Rank agreement:} the Spearman correlation $\rho$ between the order of the candidates by a score and their order by regret.
\item \emph{Regret gap:} $100\,(R_{\mathrm{MSE}} - R_{\mathrm{best}})/R_{\mathrm{pool}}$, the absolute excess regret $R_{\mathrm{MSE}} - R_{\mathrm{best}}$ as a percentage of its denominator, the pool-mean regret.
\item \emph{Regret relative to the perfect-information cost:} the regret of a decision divided by the optimal cost under the true parameter. It measures how expensive the decision is, which can be large even when the best candidate was chosen.
\item \emph{Gap closed:} $100\,(R_{\mathrm{MSE}} - R_{\mathrm{rule}})/(R_{\mathrm{MSE}} - R_{\mathrm{best}})$, the percentage of the absolute excess regret $R_{\mathrm{MSE}} - R_{\mathrm{best}}$ that a rule removes. Its denominator is the MSE-to-hindsight gap, so the measure is undefined when $R_{\mathrm{MSE}} = R_{\mathrm{best}}$. Negative values indicate higher regret than the MSE pick.
\end{itemize}
Unless stated otherwise, regrets are averaged over seeds before either ratio is taken. Section~\ref{sec:diagnostics} applies these measures to diagnostic comparisons of MSE and regret, and Section~\ref{sec:selection} to prospective selection and averaging under distribution shift.

\section{Diagnostic Comparisons: Metric Agreement and Selection Loss}
\label{sec:diagnostics}
Table~\ref{tab:master} separates two diagnostic questions for each task and label source. The first is whether MSE orders the entire pool as target-period regret does, which the Spearman correlation $\rho$ measures. The second is how much is lost by deploying the lowest-MSE candidate instead of the best one in hindsight, which the regret gap captures. Every entry uses target-period regret, and the two blocks differ only in whether MSE is computed on historical or on target-period labels.

\begin{table}[t]
\centering\footnotesize
\caption{Agreement between MSE and target-period regret. $\rho$ is the Spearman correlation across candidates, averaged over seeds. It is computed over $M=5$ candidates, including the near-duplicates OLS and ridge on energy and NYC, so it takes discrete values and is sensitive to near-ties. Exact ties, which occur only on the three vertex tasks, are ordered by candidate index; average ranks would change no entry by more than $0.02$. Gap is the excess regret of the lowest-MSE candidate over the regret-best candidate, with both regrets averaged over seeds and expressed as a percentage of the average pool-mean regret. An entry of $0\%$ is exact, i.e., MSE selects the regret-best candidate in every seed; nonzero gaps below $1\%$ are shown with additional decimals. ``Historical MSE'' is available before deployment and, on NYC, is computed on source-period medians; ``target-period MSE'' reads deployment outcomes and is a diagnostic only. A dash marks an unavailable score: the newsvendor candidates are retrained for each split, so no historical score exists for the same models, and target-period MSE was not stored for the covering MILP.}
\label{tab:master}
\setlength{\tabcolsep}{5pt}
\begin{tabular}{@{}llccccc@{}}
\toprule
 & & & \multicolumn{2}{c}{\textbf{Historical MSE}} & \multicolumn{2}{c}{\textbf{Target-period MSE}} \\
\cmidrule(lr){4-5}\cmidrule(l){6-7}
\textbf{Task} & \textbf{Decision} & \textbf{Seeds} & $\rho$ & \textbf{Gap} & $\rho$ & \textbf{Gap} \\
\midrule
\multicolumn{7}{@{}l}{\textit{\textbf{Objective FEP}}}\\
Shortest path      & vertex   & $10$ & $0.71$  & $10\%$ & $0.73$  & $10\%$ \\
Knapsack           & vertex   & $10$ & $0.63$  & $23\%$ & $0.66$  & $23\%$ \\
NYC matching       & vertex   & $5$  & $-0.04$ & $8\%$  & $-0.14$ & $8\%$ \\
NYC Sinkhorn       & interior & $5$  & $-0.82$ & $11\%$ & $-0.92$ & $11\%$ \\
\midrule
\multicolumn{7}{@{}l}{\textit{\textbf{Constraint FEP}}}\\
Newsvendor         & continuous    & $30$ & --     & --      & $0.76$  & $0.3\%$ \\
Synthetic covering & continuous    & $5$  & $0.96$ & $0.02\%$ & $-0.66$ & $17\%$ \\
Synthetic covering & combinatorial & $5$  & $1.00$ & $0\%$   & $-0.70$ & $47\%$ \\
Energy dispatch    & continuous    & $5$  & $0.56$ & $5\%$   & $0.14$  & $20\%$ \\
Unit commitment    & combinatorial & $5$  & $0.58$ & $7\%$   & $0.16$  & $24\%$ \\
Covering MILP      & combinatorial & $30$ & $-0.75$ & $123\%$ & --     & -- \\
\bottomrule
\end{tabular}
\end{table}

On synthetic covering, historical validation MSE, measured before the shift, selects the regret-best candidate in four of five seeds on the continuous track and in all five on the combinatorial one, so its selection gap is exactly zero on the latter and $0.02\%$ on the former. It also orders the pool almost perfectly. Target-period MSE ranks the same trained models predominantly in reverse ($\rho = -0.66$ and $-0.70$).

The signs of the prediction errors are consistent with this negative correlation, although mean signed errors alone do not establish its cause. In four of five seeds, target-period MSE prefers OLS or ridge, the two models that under-predict demand on average after the shift and incur the highest mean regret, and the penalty for shortfall is the larger one. The other three over-predict by a wider margin on average (Appendix~\ref{app:controlled}), which raises their MSE but is penalized less per unit. Since both scores face the same regret, the difference in $\rho$ reflects a change in the MSE order of the candidates between the two periods.

The energy fleet behaves similarly, with target-period MSE nearly uninformative and historical validation MSE selecting the regret-best candidate in four of five seeds on each track. For the covering MILP only the historical block is available, because target-period MSE was not stored. There, historical validation itself ranks and selects poorly, with $\rho = -0.75$ and a regret gap of $123\%$ of the pool mean; Section~\ref{sec:selection} studies that failure in detail.

On NYC, the data on which MSE is computed can change which candidate is selected. MSE on raw source trips, held out from training, selects the lowest-regret Sinkhorn candidate in all five seeds, both on the $61$ diagnostic instances and on the $31$ of them that Table~\ref{tab:matched} uses for evaluation.

MSE on the travel-time medians, i.e., on the matrix $\theta$ that enters the decision, instead nearly reverses the regret order under the Sinkhorn plan. With target-period medians $\rho = -0.92$, and with source-period medians $\rho = -0.82$ whether regret is evaluated on the target or on the source period; the regret gap is $11\%$ in all three cases. Drift between the periods is thus not required for the disagreement, although these comparisons do not isolate its effect. Under the matching, which uses the same data and predictions but has a vertex optimum, the two orders are nearly unrelated ($\rho = -0.14$), with a regret gap of $8\%$.

The vertex tasks qualify the role of geometry. On shortest path and knapsack the orders agree in most respects ($\rho$ between $0.63$ and $0.73$), which is compatible with the insensitivity of a vertex to small errors; we did not measure whether the cost errors fall within the margin of Proposition~\ref{prop:regimes}(2). The knapsack gap of $23\%$ nevertheless exceeds the $11\%$ of the interior NYC track. The newsvendor, whose cost is an asymmetric piecewise-linear function of the demand error, shows agreement ($\rho = 0.76$) and a small but nonzero gap of $0.3\%$, since MSE misses the regret-best candidate in $11$ of $30$ runs. The taxonomy therefore indicates mechanisms through which MSE and regret can diverge; it does not predict the size of the gap, which also depends on the pool and on the shift.

On one covering program, MSE ranks the candidates poorly whether the models predict the facility costs, which set the objective, or the demand, which sets the constraint ($\rho = 0.08$ and $-0.22$), yet choosing the lowest-MSE candidate has very different costs in the two modes. Table~\ref{tab:pair} reports this target-period diagnostic. Relative to the best candidate, the lowest-MSE choice adds $0.18$ percentage points of the perfect-information cost when costs are predicted, and $121.8$ points when demand is predicted.

This contrast does not isolate the effect of the FEP, because the predicted quantity changes along with its entry point: facility costs form a vector, whereas demand is a scalar. Table~\ref{tab:exp_design} lists the instances and outcomes used for each score.

\begin{table}[!ht]
\centering\footnotesize
\caption{One covering program, two predicted quantities: a target-period diagnostic over five seeds. The first four columns give regret as a percentage of the perfect-information cost. Within a seed, the numerator and the denominator are each averaged over the $400$ instances before division, so the percentage is a ratio of averages rather than an average of per-instance ratios; the five seed-level percentages are then averaged. The last three columns describe the selection: ``Extra'' is the lowest-MSE column minus the best column, in percentage points, and ``Regret gap'' is $100\,(R_{\mathrm{MSE}} - R_{\mathrm{best}})/R_{\mathrm{pool}}$, i.e., the ``Extra'' column divided by the ``Pool mean'' column, with both averaged over seeds before division. Absolute values are not comparable with Table~\ref{tab:matched}, which uses noisy realized demand on a separate test set.}
\label{tab:pair}
\setlength{\tabcolsep}{2.4pt}
\begin{tabular}{@{}lcccccccc@{}}
\toprule
 & & \multicolumn{4}{c}{\textbf{Regret (\% of perfect-information cost)}} & \multicolumn{3}{c}{\textbf{Cost of the selection}} \\
\cmidrule(lr){3-6}\cmidrule(l){7-9}
\textbf{Predicted quantity} & \textbf{FEP} & Lowest-MSE & Best & Pool mean & Worst & Extra & Regret gap & $\rho$ \\
\midrule
Facility costs ($14$-dim.) & objective  & $0.52$ & $0.34$ & $0.51$ & $0.68$ & $0.18$ & $35\%$ & $0.08$ \\
Demand (scalar)            & constraint & $149.5$ & $27.7$ & $101.0$ & $163.1$ & $121.8$ & $121\%$ & $-0.22$ \\
\bottomrule
\end{tabular}
\end{table}

\begin{figure}[!ht]
\centering
\includegraphics{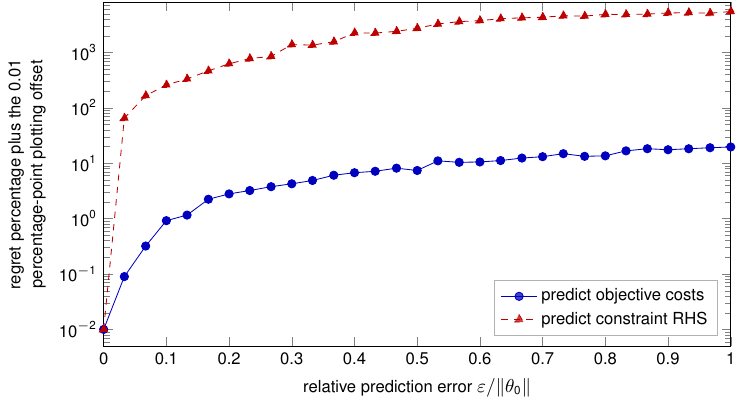}
\caption{One covering program, two perturbed quantities: regret (percent of the perfect-information cost) against the relative error $\varepsilon/\|\theta_0\|$ applied to the true objective costs (Euclidean norm) or to the true demand (absolute value), on $80$ unshifted instances. No model is trained. Each point uses one random perturbation per instance and divides mean regret by mean perfect-information cost. The vertical axis shows the regret percentage plus a plotting offset of $0.01$ percentage points. Appendix~\ref{app:controlled} describes the perturbations and the treatment of infeasible demands.}\label{fig:milp}
\end{figure}

The contrast between costs and demand also appears when prediction errors are introduced directly, without fitting or selecting a model (Figure~\ref{fig:milp}). We perturb the true costs or the true demand of the same program by a controlled relative amount on $80$ unshifted instances. At a relative error of about $7\%$, regret is $166\%$ of the perfect-information cost when demand is perturbed and below $1\%$ when costs are. At this level every perturbed demand is feasible. At every nonzero perturbation in the figure, the demand curve lies two to three orders of magnitude above the cost curve. At relative errors above $0.2$, however, some perturbed demands exceed the total capacity, and the demand curve then also reflects the fallback of the implementation, which selects no facility in that case. The gap remains above two orders of magnitude when both curves are restricted to the instances with feasible perturbed demand (Appendix~\ref{app:controlled}).

The caveat above applies here as well, since the perturbed quantity and its entry point vary together. The levels are also not comparable with those of Table~\ref{tab:pair}, which averages trained models over five seeds on shifted instances.

Taken together, these diagnostics show that a poor target-period ranking does not imply a costly historical selection, as synthetic covering illustrates, whereas on the covering MILP the historical score itself fails. Section~\ref{sec:selection} examines how prospective rules and forecast averaging perform there, and on energy and NYC.

\section{Choosing among Trained Models under Distribution Shift}
\label{sec:selection}
This section asks which information, available at selection time, lowers the deployment regret of the model that is chosen, and whether averaging the forecasts is preferable to choosing one. Table~\ref{tab:matched} compares the rules by what they read, on identical datasets, splits, seeds and candidate pools. The covering MILP has a controlled covariate shift, whereas energy and NYC have temporal drift, in which the conditional distribution of outcomes may change as well.

\paragraph{Rules and the information they read.} Two rules use historical labels only: validation MSE, computed on source data held out from training, and \emph{historical regret}, the mean decision regret of each candidate on labeled source data (the same held-out instances on the covering MILP and on energy, and the source-period medians on NYC). Two rules also read unlabeled deployment covariates. IWCV reweights historical regret by an estimated density ratio between target and source covariates \citep{sugiyama2007iwcv}. The world-model selector scores each candidate's decisions on the deployment covariates, against pseudo-labels from a regressor fitted on source data.

Forecast averaging is a deployment strategy rather than a selection rule: it feeds the mean of the candidates' predictions to the solver. Two references read target labels and are unavailable before deployment: \emph{shifted validation} selects on labeled target-period instances other than the test instances, and the \emph{best candidate in hindsight} is chosen on the test outcomes themselves.

\paragraph{The world-model score.} We use a gradient-boosted regressor, which outputs \emph{point} predictions $\hat{y}(x)$, an estimate of the conditional mean $\mu(x) = \mathbb{E}[y \mid x]$. For unlabeled deployment covariates $x_1,\dots,x_n$ drawn from the target marginal $q$, each candidate $m$ with decision rule $z_m(x)$ and realized cost $c(z, y)$ receives the score
\begin{equation}
\label{eq:wmscore}
\hat{J}_m = \frac{1}{n}\sum_{i=1}^{n} c\big(z_m(x_i), \hat{y}(x_i)\big), \qquad \hat{m} = \argmin_{m \in \mathcal{M}} \hat{J}_m .
\end{equation}
The score targets the risk $J_m = \mathbb{E}_{x\sim q}\,\mathbb{E}[c(z_m(x), y) \mid x]$ under \emph{covariate shift}, in which the marginal $p(x)$ moves but $p(y \mid x)$ does not. It needs a batch of deployment covariates in advance, which excludes settings where the target distribution is revealed only as decisions are made.

Let $m^\star$ be the candidate that minimizes the true risk $J_m$, and suppose that the score error is uniformly bounded, $\max_{m \in \mathcal{M}} |\hat{J}_m - J_m| \le \varepsilon$. Since $\hat{m}$ minimizes the score,
$J_{\hat{m}} \le \hat{J}_{\hat{m}} + \varepsilon \le \hat{J}_{m^\star} + \varepsilon \le J_{m^\star} + 2\varepsilon$,
so the risk of the selected candidate is within $2\varepsilon$ of the minimum. Hence $\hat{m} = m^\star$ whenever the risk of every other candidate exceeds $J_{m^\star}$ by more than $2\varepsilon$.

\paragraph{What limits the world-model score.} The uniform score-error condition is sufficient and concerns the accuracy of the scores, not of the pseudo-labels, and a stable $p(y\mid x)$ with overlap does not guarantee it. When the realized cost is affine in the outcome, as for a linear objective with predicted cost weights, the pseudo-label bias is governed by the error of $\hat{y}$ as an estimate of the conditional mean; the total score error also contains the sampling error from scoring on finitely many covariates. At the constraint FEP, the recourse cost is nonlinear in $y$, and $\mathbb{E}[c(z,y)\mid x]$ can differ from $c(z, \mu(x))$. Point pseudo-labels can then carry a Jensen bias, which depends on the candidate and favors plans that track the conditional mean (Appendix~\ref{app:proofs}).

Under concept drift, where $p(y \mid x)$ changes, source-trained pseudo-labels can also be biased for the target conditional mean, although a change in the conditional distribution can leave its mean unchanged. When we imposed such drift (Appendix~\ref{app:drift}), a diagnostic based on the growth of the world model's error tracked the drift level, but its association with excess regret was weak across runs at the same level.

\begin{table}[t]
\centering\footnotesize
\caption{Matched comparison: mean test regret (absolute units) on identical datasets, splits, seeds and candidate pools, with the information each rule reads (S: source labels; T$_x$: a separate batch of unlabeled target-period covariates used for selection; T$_y$: target labels, which are those of the same batch except for the best candidate in hindsight, where they are the test labels). A dash means that a rule needs no data beyond the trained pool; every rule, averaging included, reads the covariates of each test instance to form its predictions. $\Delta$ is the paired difference from validation MSE with a $95\%$ $t$-interval over seeds; W/T/L counts strict wins, ties and losses against it. Regret is computed against noisy realized demand on the covering MILP and realized demand on energy (dispatch track, six-unit fleet). The ensemble deploys the average of the candidates' predictions rather than one candidate. Shifted validation and the best candidate in hindsight read target labels and are references, not deployable rules, and the uniform draw from the pool is a baseline equal to the pool mean. On NYC, three MSE scores are reported because they differ in provenance: raw source trips held out from training; source-period medians; and the labeled target-period medians of the $30$ selection instances, which no deployable rule could read. Historical regret and IWCV on NYC use the source-period medians. Test regret there is measured on the other $31$ target-period instances. The NYC covariates are retrospective: they include median fares computed from the same target-period trips as the travel-time labels.}
\label{tab:matched}
\setlength{\tabcolsep}{2pt}
\begin{tabular}{@{}llccccccc@{}}
\toprule
 & & \multicolumn{3}{c}{\textbf{Covering MILP (30 seeds)}} & \multicolumn{3}{c}{\textbf{Energy (20 seeds)}} & \textbf{NYC (5 seeds)} \\
\cmidrule(lr){3-5}\cmidrule(lr){6-8}\cmidrule(lr){9-9}
\textbf{Rule} & \textbf{Info.} & Regret & $\Delta$ vs.\ MSE & W/T/L & Regret & $\Delta$ vs.\ MSE & W/T/L & Regret \\
\midrule
Validation MSE (held-out data) & S & $89.68$ & -- & -- & $948.58$ & -- & -- & $16.363$ \\
\quad MSE on source medians & S & & & & & & & $18.361$ \\
\quad MSE on target medians & T$_x$, T$_y$ & & & & & & & $18.362$ \\
Historical regret & S & $72.02$ & $-17.7 \pm 12.9$ & 12/12/6 & $964.88$ & $+16.3 \pm 45.8$ & 3/15/2 & $16.438$ \\
IWCV regret & S, T$_x$ & $23.27$ & $-66.4 \pm 9.0$ & 29/1/0 & $966.60$ & $+18.0 \pm 45.6$ & 2/15/3 & $16.363$ \\
World model & S, T$_x$ & $27.71$ & $-62.0 \pm 9.5$ & 29/0/1 & $978.61$ & $+30.0 \pm 49.0$ & 3/13/4 & $16.363$ \\
\midrule
Prediction ensemble & -- & $25.79$ & $-63.9 \pm 7.4$ & 30/0/0 & $828.25$ & $-120.3 \pm 68.2$ & 16/0/4 & $17.303$ \\
\midrule
Baseline: uniform draw (pool mean) & -- & $57.73$ & $-31.9 \pm 6.3$ & 27/0/3 & $1157.83$ & $+209.3 \pm 65.9$ & 1/0/19 & $17.457$ \\
Shifted validation & T$_x$, T$_y$ & $19.05$ & $-70.6 \pm 7.8$ & 30/0/0 & $947.91$ & $-0.7 \pm 27.7$ & 3/15/2 & $16.363$ \\
Best candidate in hindsight & T$_y$ & $18.92$ & & & $920.54$ & & & $16.363$ \\
\bottomrule
\end{tabular}
\\[2pt]
\parbox{0.97\textwidth}{\footnotesize Gap closed on the covering MILP: $94\%$ by IWCV, $90\%$ by the ensemble, $88\%$ by the world model and $25\%$ by historical regret. Paired differences: $4.4 \pm 8.5$ between the world model and IWCV, $1.9 \pm 6.9$ between the world model and the ensemble, and $-2.5 \pm 5.5$ between IWCV and the ensemble.}
\end{table}

\paragraph{Covering MILP: deployable rules and averaging.} In Table~\ref{tab:matched}, validation MSE never selects the hindsight-best candidate, and its mean regret of $89.68$ exceeds that of a uniform draw from the pool ($57.73$) and is more than four times that of the best candidate ($18.92$). Scoring by regret instead of MSE on the same held-out data closes $25\%$ of the gap ($72.02$; $\Delta = -17.7 \pm 12.9$).

IWCV, the world-model selector and forecast averaging each close roughly $90\%$ of the gap, with no detectable paired differences among them. The two selection rules read unlabeled target covariates in addition to source labels, whereas averaging needs no separate target sample to fit or tune the ensemble. The IWCV result rests on few effective observations: its weights are clipped at their $99$th percentile, and the median effective sample size after clipping is $18$ of $400$ source-validation instances (Appendix~\ref{app:matched}).

The world model predicts the same parameter as the candidates, so one could also deploy its predictions directly. Doing so closes only $4\%$ of the gap, whereas using its scores to select a candidate closes $88\%$.

\paragraph{Covering MILP: scope and a retrospective observation.} The evidence is specific to one program: its capacities, base costs and demand function are fixed, and the seeds vary only the data and the training. In hindsight, always deploying the regularized MLP attains $19.15$, close to the best candidate. We identified that architecture from test outcomes, so it is not a competing rule (Appendix~\ref{app:matched}). The regularized MLP was best in $27$ of $30$ seeds on this fixed covering program.

\paragraph{Energy dispatch.} On energy, validation MSE is already a useful rule. It selects the hindsight-best candidate in $13$ of $20$ seeds and improves on a uniform draw from the pool in $19$, and the distance to the best candidate is small ($948.58$ against $920.54$). Only averaging improves on it reliably across training seeds. None of the single-candidate rules does, including shifted validation: labels from the selection period ($50$--$75\%$ of the series) do not identify the candidate that is best on the test period ($75$--$100\%$). The ensemble attains $828.25$, below even the hindsight-best single candidate, with $\Delta = -120.3 \pm 68.2$. The series is split once, so these intervals describe variation over training seeds on the observed split and do not extend to other periods of temporal drift.

\paragraph{NYC.} The NYC column of Table~\ref{tab:matched} is a retrospective comparison on distinct assignment instances whose cost matrices come from overlapping period aggregates, not an independent replication. Of the evaluation matrix cells, $92\%$ use medians that also occur in the selection instances. The source-period medians include trips on which the candidates were trained, and the median fares that serve as target covariates are derived from the same target-period trips as the travel-time labels (Appendix~\ref{app:protocol}). Within this limit, raw-trip validation MSE and the world-model selector both select the hindsight-best candidate in all five seeds ($16.363$), as do IWCV and shifted validation; historical regret does so in four. NYC therefore offers no evidence that the world model improves on conventional validation: raw-trip validation MSE leaves single-candidate rules no remaining gap to close. Forecast averaging is not restricted to one candidate and still differs, attaining $17.303$, which is inferior to raw-trip validation MSE. MSE on the travel-time medians selects OLS or ridge ($18.36$), whether the medians come from the source period or from the target selection instances, and averaging closes about half of the gap that the latter score leaves. NYC, like energy, uses a single temporal split.

\section{Conclusion}
\label{sec:conclusion}
This paper asked when validation MSE is an adequate basis for choosing among trained forecasters in contextual optimization. The answer depends on how the downstream problem converts prediction errors into regret. Where predictions enter, and whether the solution is a vertex, an interior point or a recourse plan, determines which errors are costly, whereas MSE weights all directions uniformly. Under a fixed evaluation distribution and a common, nonzero curvature matrix $Q$, MSE ranks every candidate pool as local quadratic regret does if and only if $Q = cI$ for some scalar $c > 0$ (Proposition~\ref{prop:select}). The empirical tasks extend beyond these assumptions, so they do not test the proposition directly. They show instead that the two rankings also disagree in broader settings, and that the consequences for selection depend on the data on which MSE is computed.

For choosing among trained models, the experiments support three conclusions. First, validation MSE can suffice under shift. On synthetic covering, it selects with almost no loss despite a negative target-period rank correlation. On the NYC Sinkhorn track, it selects the lowest-regret candidate when computed on raw held-out trips, though not on travel-time medians. Ranking disagreement in the target period therefore does not by itself imply that historical validation fails.

Second, forecast averaging is a practical option when no separate target batch is available for selection. It closes roughly $90\%$ of the gap on the covering MILP, with no detectable difference from either shift-aware rule, and it is the only strategy tested that improves on validation MSE reliably across training seeds on the observed energy split. On NYC, however, it incurs higher regret than raw-trip validation MSE, so it is not uniformly preferable.

Third, target-period rank correlation measures how well MSE and regret agree, not what is lost by selecting on historical data. Nor does total decision regret measure that loss, since part of it remains even under the best candidate in hindsight.

Testing the curvature mechanism directly, and predicting rank reversals before deployment, remain open questions. Methodologically, studies of selection under shift should report target-period rank agreement alongside the excess regret of a rule that uses only information available at selection time.

\section*{Data and code availability}
The real datasets analyzed in this study are public: the OpenML datasets \textit{electricity}, version 1 \citep{openml151}, \textit{nyc-taxi-green-dec-2016}, version 2 \citep{openml42208}, and \textit{wine\_quality}, version 1 \citep{openml287,cortez2009wine}, and the California housing \citep{pace1997sparse} and diabetes \citep{efron2004lars} datasets obtained through scikit-learn. All other data are synthetic and are produced by the generators described in Appendices~\ref{app:controlled} and~\ref{app:protocol}. The code, the generated data and the result files will be made available in a public Git repository upon acceptance.

\setlength{\bibsep}{3.5pt plus 1pt}
\bibliography{references}
\bibliographystyle{tmlr}

\clearpage
\appendix
\section{Proofs of Propositions}\label{app:proofs}
This appendix provides the proofs for the propositions stated in the main text. The proof of Regime 1 assumes that the prediction error $\delta = \hat{\theta} - \theta_0$ is small, ensuring the validity of the Taylor approximation; Regimes 2 and 3 require no such assumption.

\subsection{Proof of Proposition 1}
\begin{proof}
We analyze the decision regret, defined by \eqref{eq:regretdef} at the objective FEP and by \eqref{eq:regretrhs} at the constraint FEP, across three distinct optimization landscape structures.

\subsubsection{Regime 1: Objective FEP, Smooth Interior Landscape}
Fix $x$, and let $\theta_0$ be the realization of $Y \mid X = x$. Let $g(z;\theta)$ be twice continuously differentiable in $(z,\theta)$ and strongly convex in $z$ over the convex set $Z$, so that the Hessian matrix $H = \nabla^2_{zz}g(z^\star(\theta_0); \theta_0) \in \mathbb{R}^{n \times n}$ is strictly positive definite ($H \succ 0$). Because the true optimal decision is an interior point ($z^\star(\theta_0) \in \mathrm{interior}(Z)$), the inequality constraints are locally inactive. Thus, the first-order necessary condition for optimality holds as an identity:
\begin{equation}
\label{eq:app_stationarity}
\nabla_z g(z^\star(\theta_0); \theta_0) = 0.
\end{equation}
Expanding the true objective function $g(\cdot; \theta_0)$ in a second-order Taylor series around the true optimal decision $z^\star(\theta_0)$ along the displacement vector $\Delta z = z^\star(\hat{\theta}) - z^\star(\theta_0)$ yields $g(z^\star(\hat{\theta}); \theta_0) = g(z^\star(\theta_0); \theta_0) + \nabla_z g(z^\star(\theta_0); \theta_0)^\top \Delta z + \tfrac12 \Delta z^\top H \Delta z + o(\|\Delta z\|^2)$. Applying the first-order cancellation identity from \eqref{eq:app_stationarity} eliminates the linear term, isolating the operational regret to its quadratic curvature form:
\begin{equation}
\label{eq:app_regret_quad_base}
R(\hat{\theta}; \theta_0) = \tfrac12 \Delta z^\top H \Delta z + o(\|\Delta z\|^2).
\end{equation}

To map the parameter prediction error $\delta$ to the decision displacement $\Delta z$, we define the mapping $G: \mathbb{R}^n \times \mathbb{R}^d \to \mathbb{R}^n$ by $G(z, \theta) = \nabla_z g(z; \theta)$. By \eqref{eq:app_stationarity}, $G(z^\star(\theta_0), \theta_0) = 0$. Because $g$ is twice continuously differentiable, $G$ is continuously differentiable, and its partial derivative $\partial G / \partial z$ equals the non-singular matrix $H \succ 0$ at $(z^\star(\theta_0), \theta_0)$. The Implicit Function Theorem \citep{fiacco1983} then guarantees a unique continuously differentiable mapping $z^\star(\theta)$ in a neighborhood of $\theta_0$ that satisfies $G(z^\star(\theta), \theta) = 0$. Since $z^\star(\theta_0) \in \mathrm{interior}(Z)$ and $z^\star(\theta)$ is continuous near $\theta_0$, the point $z^\star(\hat{\theta})$ remains in $\mathrm{interior}(Z)$ for sufficiently small $\|\delta\|$, where convexity makes it the minimizer of $g(\cdot;\hat{\theta})$ over $Z$, so that $\nabla_z g(z^\star(\hat{\theta}); \hat{\theta}) = 0$. The first-order sensitivity of this implicit function is $\frac{dz^\star}{d\theta} = -( \partial G / \partial z )^{-1} ( \partial G / \partial \theta ) = -H^{-1} B$, where $B = \nabla^2_{z\theta}g(z^\star(\theta_0); \theta_0) \in \mathbb{R}^{n \times d}$ is the cross-derivative matrix. A first-order Taylor expansion of the decision mapping $z^\star(\hat{\theta})$ about $\theta_0$ maps the parametric variation directly to the decision shift:
\begin{equation}
\label{eq:app_deltaz_mapping}
\Delta z = z^\star(\hat{\theta}) - z^\star(\theta_0) = -H^{-1} B \delta + o(\|\delta\|).
\end{equation}
Since $H$ and $B$ are bounded, $\| \Delta z \| = \mathcal{O}(\|\delta\|)$, meaning $o(\|\Delta z\|^2) = o(\|\delta\|^2)$. Substituting \eqref{eq:app_deltaz_mapping} into \eqref{eq:app_regret_quad_base} yields $R(\hat{\theta}; \theta_0) = \tfrac12 ( -H^{-1} B \delta )^\top H ( -H^{-1} B \delta ) + o(\|\delta\|^2) = \tfrac12 \delta^\top B^\top H^{-1} H H^{-1} B \delta + o(\|\delta\|^2) = \tfrac12 \delta^\top ( B^\top H^{-1} B ) \delta + o(\|\delta\|^2)$. Setting $Q = B^\top H^{-1} B \in \mathbb{R}^{d \times d}$ completes the derivation for the interior regime.

\subsubsection{Regime 2: Objective FEP, Polyhedral Vertex Landscape}
Let $g(z;\theta) = c(\theta)^\top z$ over a feasible set $Z$ that is either a polytope or a finite set, for example binary vectors. If $Z$ is a polytope, a linear objective attains its minimum at a vertex, so in both cases it suffices to compare the finitely many points of $\mathcal{V}$, the vertex set of the polytope or the finite set itself. Let $z_0$ be the unique minimizer at $\theta_0$, let $\Gamma = \min_{z \in \mathcal{V}\setminus\{z_0\}} c(\theta_0)^\top(z - z_0) > 0$ be its cost gap, and let $D = \max_{z \in \mathcal{V}} \|z - z_0\|$ in a norm $\|\cdot\|$ whose dual norm is $\|\cdot\|_*$. For a perturbed cost $c(\hat{\theta}) = c(\theta_0) + \Delta c$ and any $z \in \mathcal{V}\setminus\{z_0\}$,
\[
c(\hat{\theta})^\top(z - z_0) \;\ge\; \Gamma - \|\Delta c\|_*\,D \;>\; 0 \qquad\text{whenever } \|\Delta c\|_* < \gamma := \Gamma/D,
\]
so $z_0$ remains the unique minimizer, $z^\star(\hat{\theta}) = z_0$, and $R = c(\theta_0)^\top z^\star(\hat{\theta}) - c(\theta_0)^\top z_0 = 0$. If $c$ is $L$-Lipschitz, $\|\Delta c\|_* \le L\|\delta\|$, so $\|\delta\| < \gamma/L$ suffices; $\gamma$ is a cost-space margin and $\gamma/L$ a sufficient radius in prediction space. Equivalently, uniqueness places $-c(\theta_0)$ in the interior of the normal cone of $Z$ at $z_0$, and every cost vector within $\gamma$ stays in that cone. The argument concerns the optimal decision only: it uses no optimal basis or reduced costs and therefore does not require nondegeneracy, which matters because a unique optimal vertex can correspond to several bases. Outside the ball the minimizer may change and may cease to be unique. Fix a tie-breaking rule that always returns a point of $\mathcal{V}$, i.e., a vertex of the polytope or a candidate point of the finite set. Then $R$ takes values in the finite set $\{c(\theta_0)^\top(z - z_0) : z \in \mathcal{V}\}$ and is constant on each region of cost space in which the rule selects the same point. With $c(\theta) = \theta$ this is the per-instance counterpart of the margin-type noise condition of \citet{hu2022fast}.

\subsubsection{Regime 3: Constraint FEP}
We make four assumptions. First, $\theta$ enters as the RHS of equality constraints, or of inequalities that are tight at the plan, so that the plan $z^\star(t)$ solves $V(t) = \min\{g(z) : Az = t,\ z \in Z\}$ for every $t$ in a set containing $\theta_0$ and $\hat{\theta}$. Second, $V$ is finite and subdifferentiable at $\theta_0$ and $\hat{\theta}$. Third, $V$ is convex. This holds whenever $g$ and $Z$ are convex, since the RHS-perturbed value function of a convex program is convex \citep{boyd2004convex}. Fourth, the realized cost under $\theta_0$ of a plan made for $\hat{\theta}$ is $V(\hat{\theta}) + p_u^\top u + p_o^\top o$, with shortfall $u = (\theta_0 - \hat{\theta})_+$, surplus $o = (\hat{\theta} - \theta_0)_+$ and $p_u, p_o \ge 0$, and the benchmark is $V(\theta_0)$. By \eqref{eq:regretrhs}, $R = V(\hat{\theta}) - V(\theta_0) + p_u^\top u + p_o^\top o$, and $\delta = o - u$.

\emph{Lower bound.} Convexity at $\theta_0$ gives $V(\hat{\theta}) - V(\theta_0) \ge y_0^\top(\hat{\theta} - \theta_0) = y_0^\top(o - u)$ for every $y_0 \in \partial V(\theta_0)$. \emph{Upper bound.} Convexity at $\hat{\theta}$ gives $V(\theta_0) - V(\hat{\theta}) \ge y_1^\top(u - o)$ for every $y_1 \in \partial V(\hat{\theta})$. Adding $p_u^\top u + p_o^\top o$ to both inequalities yields
\[
(p_u - y_0)^\top u + (p_o + y_0)^\top o \;\le\; R \;\le\; (p_u - y_1)^\top u + (p_o + y_1)^\top o .
\]
If $V$ is differentiable at $\theta_0$ with $\nabla V(\theta_0) = y^\star$, then $R = (p_u - y^\star)^\top u + (p_o + y^\star)^\top o + o(\|\delta\|)$, and if $\nabla V$ is $L$-Lipschitz the remainder lies in $[0, (L/2)\|\delta\|^2]$.

\emph{Nonnegativity.} For any $t$, convexity gives $V(t) \ge V(\theta_0) + y_0^\top((t-\theta_0)_+ - (\theta_0 - t)_+)$, so $V(t) + p_u^\top(\theta_0 - t)_+ + p_o^\top(t - \theta_0)_+ \ge V(\theta_0) + (p_u - y_0)^\top(\theta_0 - t)_+ + (p_o + y_0)^\top(t - \theta_0)_+ \ge V(\theta_0)$ whenever $-p_o \le y_0 \le p_u$. The benchmark is then the recourse-optimal cost, and $R \ge 0$. Both inequalities are needed: with $V(t) = -10t$ and $p_o = 5$, over-prediction yields $R < 0$.

The exact shortfall and surplus are essential: if a covering constraint is slack at the plan, the realized shortfall is smaller and the bounds can fail. The energy dispatch balance is an equality, so the realized-cost form holds exactly there. For the dispatch tasks we distinguish two objects. The \emph{analytic dispatch value function} $V$ is the optimal cost of the quadratic program; it is convex and continuously differentiable, with marginal cost $V'(d) \in [10, 105]$. The \emph{grid interpolant} $\widetilde{V}$, which the experiments evaluate, interpolates $V$ linearly between $481$ equally spaced demands from $0$ to $120$ MW, i.e., at a spacing of $0.25$ MW. It is also convex, and its chord slopes are averages of $V'$. All chord slopes lie in $[10, 105]$. At a grid endpoint, the adjacent chord slope provides a subgradient in that interval. Because regret uses $\widetilde{V}$ at both the predicted and the true demand, the bounds hold exactly for $\widetilde{V}$ with its own subgradients. The differentiable first-order form applies instead to $V$ and, away from the knots, to $\widetilde{V}$. Forecasts and realized demand lie in $[0, 120]$ MW (Appendix~\ref{app:protocol}), so both functions are finite wherever they are evaluated. The penalties $p_u = 250$ and $p_o = 5$ satisfy the nonnegativity condition for each. Regime 3 does not cover unit commitment or the covering MILP, where $V$ is not convex and regret is piecewise constant in $\hat{\theta}$.
\end{proof}

\subsection{Proof of Proposition 2}
\begin{proof}
Let $\Sigma_m = \mathbb{E}[\delta_m \delta_m^\top] \succeq 0$, which is finite by assumption. By the trace identity, $\mathrm{MSE}_m = \mathbb{E}[\|\delta_m\|^2] = \operatorname{tr}(\Sigma_m)$ and $\overline{R}_m = \tfrac12 \mathbb{E}[\delta_m^\top Q \delta_m] = \tfrac12 \operatorname{tr}(Q \Sigma_m)$.

\subsubsection{Isotropic Errors}
Assume that the second-moment error matrices are isotropic ($\Sigma_m = \sigma_m^2 I$ with second-moment scale $\sigma_m^2 > 0$). Then $\mathrm{MSE}_m = d \sigma_m^2$ and $\overline{R}_m = \tfrac12 \sigma_m^2 \operatorname{tr}(Q)$. Since $Q \succeq 0$ and $Q \neq 0$, $\operatorname{tr}(Q) > 0$, so both quantities are strictly increasing in $\sigma_m^2$. Hence $\mathrm{MSE}_a < \mathrm{MSE}_b \iff \sigma_a^2 < \sigma_b^2 \iff \overline{R}_a < \overline{R}_b$ for every pair $a, b \in \mathcal{M}$.

\subsubsection{Isotropic Landscapes}
If $Q = cI$ with $c > 0$, then $\overline{R}_m = \tfrac{c}{2} \operatorname{tr}(\Sigma_m) = \tfrac{c}{2} \mathrm{MSE}_m$, so the two rankings coincide for every collection $\{\Sigma_m \succeq 0\}$.

Conversely, suppose that $Q \neq 0$ and $Q \neq cI$ for every $c > 0$. Since $Q$ is symmetric and positive semidefinite, its extreme eigenvalues satisfy $0 \le \lambda_{\min} < \lambda_{\max}$. The construction below then gives two second-moment matrices that MSE and $\overline{R}$ order differently, so $Q = cI$ is necessary.

\subsubsection{Ranking Inversion}
Let $u$ and $v$ be orthonormal eigenvectors with $Qu = \lambda_{\min}u$ and $Qv = \lambda_{\max}v$, and choose $t, s > 0$ such that
\begin{equation}
\label{eq:app_sandwich_cond}
\frac{\lambda_{\min}}{\lambda_{\max}} < \frac{t}{s} < 1.
\end{equation}
Let $\Sigma_a = t v v^\top$ and $\Sigma_b = s u u^\top$. Then $\mathrm{MSE}_a = t$ and $\mathrm{MSE}_b = s$, whereas $\overline{R}_a = \tfrac12 t\, v^\top Q v = \tfrac12 t \lambda_{\max}$ and $\overline{R}_b = \tfrac12 s\, u^\top Q u = \tfrac12 s \lambda_{\min}$. The right inequality in \eqref{eq:app_sandwich_cond} gives $\mathrm{MSE}_a < \mathrm{MSE}_b$, and the left one gives $t \lambda_{\max} > s \lambda_{\min}$, i.e., $\overline{R}_a > \overline{R}_b$.
\end{proof}

\subsubsection{Scope of Proposition 2 under shift}
If $Q$ varies across instances, the expected quadratic regret is $\overline{R}_m = \tfrac12 \mathbb{E}[\delta_m^\top Q(\theta_0)\delta_m]$ rather than $\tfrac12\operatorname{tr}(Q\Sigma_m)$. Isotropy at every instance is then not sufficient: if $Q(\theta_0) = c(\theta_0) I$ with a nonconstant scalar weight, rankings can already reverse when the errors of some candidates concentrate on instances where $c(\theta_0)$ is large. Over unrestricted joint laws of $(\delta_m, \theta_0)$ with finite second moments, and unless $Q(\theta_0) = 0$ almost surely, agreement for every pool requires $Q(\theta_0) = cI$ almost surely for a single constant $c > 0$. Selection reads the source loss $\mathrm{MSE}^S_m = \mathbb{E}_S\|\delta_m\|^2$, while deployment incurs $\overline{R}^T_m = \tfrac12\mathbb{E}_T[\delta_m^\top Q(\theta_0)\delta_m]$. Agreement of the two rankings for every pool is guaranteed if $Q(\theta_0) = cI$ almost surely on the target, with $c > 0$ constant, and the shift preserves the MSE order. Neither condition alone suffices: with $Q \neq cI$ and no shift, Proposition~\ref{prop:select} already admits an inversion, and with $Q = cI$ a shift that reverses the MSE order also misselects. For a specific pool, neither condition is necessary.

\subsection{Pseudo-label scoring: error decomposition}
Write $\hat{J}_m - J_m = S_m + B_m$, with sampling error $S_m = \frac1n\sum_i c(z_m(x_i), \hat{y}(x_i)) - \mathbb{E}_q c(z_m(x), \hat{y}(x))$ and pseudo-label bias $B_m = \mathbb{E}_q[c(z_m(x), \hat{y}(x)) - \mathbb{E}[c(z_m(x), y)\mid x]]$.

\emph{Sampling.} Condition on the fitted models, so that the decision rules $z_m$ and the pseudo-label function $\hat{y}$ are fixed, and let $x_1,\dots,x_n$ be independent and identically distributed draws from $q$ that were used to fit neither. If each score term $c(z_m(x),\hat{y}(x))$ lies in $[0,\bar{C}]$ almost surely, Hoeffding's inequality and a union bound over the $M$ fixed candidates give $\max_m |S_m| \le \bar{C}\sqrt{\log(2M/\eta)/(2n)}$ with conditional probability at least $1 - \eta$. The bound controls $S_m$ only and says nothing about the bias $B_m$. It does not cover the temporal-block experiments as analyzed here: the energy selection inputs are consecutive observations of one series, and the NYC instances are drawn from one table of period medians and share its entries. A dependence-aware bound would require a separate argument, which we do not provide. The selection guarantee of Section~\ref{sec:selection} is unaffected, since it is a deterministic statement about any scores that satisfy its accuracy condition, however they were obtained.

\emph{Affine-in-outcome costs.} If $c(z, y) = \alpha(z) + \beta(z)^\top y$ with $\|\beta(z)\|_* \le \bar{\beta}$ on the feasible set, as for a linear objective with predicted cost weights (but not, for example, the newsvendor cost, which is piecewise linear in demand), then $B_m = \mathbb{E}_q[\beta(z_m(x))^\top(\hat{y}(x) - \mu(x))]$ and, with $w = dq/dp$, $|B_m| \le \bar{\beta}\,(\mathbb{E}_p[w^2])^{1/2}(\mathbb{E}_p\|\hat{y} - \mu\|^2)^{1/2}$ by Cauchy--Schwarz. Pairwise, $|B_m - B_{m'}| \le \mathbb{E}_q[\|\beta(z_m(x)) - \beta(z_{m'}(x))\|_*\,\|\hat{y}(x) - \mu(x)\|]$, so candidates that make similar decisions have nearly cancelling bias. Sufficient conditions are therefore a stable $p(y\mid x)$, overlap ($\mathbb{E}_p[w^2] < \infty$), and small conditional-mean error on the source.

\emph{Recourse costs.} For $c(z,y) = g(z) + p_u^\top(y - a(z))_+ + p_o^\top(a(z) - y)_+$, as on the continuous constraint tracks and the covering MILP, write $h(t) = p_u t_+ + p_o(-t)_+$ per coordinate. The Jensen gap $G(z,x) = \mathbb{E}[h(y - a(z))\mid x] - h(\mu(x) - a(z))$ lies in $[0, \tfrac{p_u + p_o}{2}\,\mathbb{E}[|y - \mu(x)|\mid x]]$. It depends on the candidate through $a(z_m(x))$, is largest when the plan sits near $\mu(x)$, and persists even when $\hat{y} = \mu$, so point pseudo-labels can favor plans that track the mean. An unconstrained minimizer of the conditional expected scalar recourse loss alone is instead a quantile of $p(y \mid x)$, although the optimal plan of the full problem also depends on planning costs and feasibility constraints. Scoring with samples $y_{ik}$ from a conditional model $\hat{p}(\cdot\mid x)$ removes the Jensen term: since $c$ is $\max(p_u, p_o)$-Lipschitz in $y$ under the $\ell_1$ metric, the bias is at most $\max(p_u,p_o)\,\mathbb{E}_q W_1(\hat{p}(\cdot\mid x), p(\cdot\mid x))$. On the covering MILP, scoring at the true conditional mean closed $76\%$ of the gap, compared with $88\%$ for the fitted world model; this comparison does not isolate Jensen bias.

\section{Controlled Tasks}\label{app:controlled}
This appendix gives the generators of the controlled tasks and reports two further tasks in which the candidates learn an objective surface rather than a parameter.

\paragraph{Covering program.} The program selects a subset $S$ of $N{=}14$ facilities with capacities $\kappa_j$ and costs $c_j$ to meet a demand $D$ at minimum cost, $\min_{x\in\{0,1\}^N}\sum_j c_j x_j$ subject to $\sum_j \kappa_j\, x_j \ge D$, solved to exact optimality by enumeration over the $2^N$ subsets. Capacities are drawn uniformly from $[4,20]$ and base costs $\bar{c}_j$ from $[1,4]$. For a feature vector $x \in \mathbb{R}^5$, the facility costs are $c_j(x) = \bar{c}_j\,(1 + 0.6\,\operatorname{sat}(w_j^\top x))$ and the mean demand is $D(x) = D_{\text{base}}\,(1 + 0.5\,\operatorname{sat}(w_D^\top x))$, where $\operatorname{sat}(t) = 1/(1+e^{-t})$ is the logistic function, $D_{\text{base}} = 0.55\sum_j \kappa_j$ is the base demand, and the entries of $w_j$ and $w_D$ are uniform on $[-1,1]$. These quantities are drawn once and held fixed; seeds vary the samples and the training. Features are drawn from $\mathcal{N}(0,I)$ for the source and from a distribution whose mean is shifted by two standard deviations in every feature for the target. Labels carry Gaussian noise with standard deviation equal to $20\%$ of $D_{\text{base}}$ for demand and of the average base cost for facility costs. The chosen set is operated under the true demand with a shortfall penalty $\mathrm{VOLL}\cdot\max(D-\sum_{j\in S}\kappa_j,\,0)$, where $\mathrm{VOLL} = 12$ is the value of lost load. Capacities and demand are continuous, so the capacity constraint is nearly tight but not exactly binding at the optimum. On $2{,}000$ shifted instances ($5$ seeds of $400$), the surplus capacity of the optimal subset is never zero and has median $1.2\%$, $90$th percentile $2.9\%$ and maximum $6.4\%$ of demand. Demand labels in all sets (training, scoring and test) and demand forecasts are clipped to the interval from $1$ to the total capacity $\sum_j \kappa_j$, before MSE or regret is computed. The upper limit binds for few labels ($13$ of the $12{,}000$ test labels behind Table~\ref{tab:matched}) and the lower one for none, and the conditional-mean demand used in Table~\ref{tab:pair} is at most $82.5\%$ of capacity. Every realized demand is therefore feasible, and the perfect-information benchmark, the least-cost subset that covers the true demand, is always defined; a label above capacity is replaced by the capacity itself.
Regret is measured against the hard-constraint optimum rather than the recourse optimum, so per-instance regret can be slightly negative (at most $0.7\%$ of evaluation instances, minimum $-1.64$). Replacing the benchmark by the recourse optimum raises mean regret by $0.01$. A benchmark change that is common to all candidates preserves their rankings, the differences between them and the percentage of the MSE-to-best gap closed, whereas the pool-normalized regret gap can change because its denominator, the pool-mean regret, does.

\paragraph{Covering pair (Table~\ref{tab:pair}).} For each of five seeds, every model class is trained on $1{,}500$ source instances, once on the cost vector and once on the demand. Both MSE and regret are then computed on the same $400$ shifted instances. MSE uses the noisy outcomes, whereas regret is evaluated at the conditional-mean cost and demand, so the perfect-information cost (about $20.2$ per instance) refers to the conditional mean. The lowest-MSE candidate is ridge in every seed and in both modes. In the objective mode its regret averages $0.52\%$ of that cost, while the $0.68\%$ reported as ``worst'' averages the highest regret in the pool within each seed. The matched comparison of Table~\ref{tab:matched} uses the demand mode of the same program but evaluates regret against noisy realized demand on a separate target test set of $400$ instances, so absolute regrets in the two tables are not comparable. Percentages in Table~\ref{tab:pair} divide the mean regret of a seed by its mean perfect-information cost and then average over seeds.

\paragraph{Perturbation experiment (Figure~\ref{fig:milp}).} No model is trained in this experiment. On $80$ unshifted instances, the cost vector is perturbed in a uniformly random direction, with magnitude $\varepsilon$ measured in the Euclidean norm relative to $\|\theta_0\|_2$, and the demand is multiplied by one plus or minus the same relative error, with a random sign. Each of the $31$ equally spaced error levels from zero to one uses one new draw per instance. At each level, regret is averaged over the instances and divided by the average perfect-information cost, and the figure adds $0.01$ percentage points to the result so that zero can be drawn on the logarithmic axis. Perturbed costs are not truncated at zero. A perturbed demand may exceed the total capacity, in which case no subset is feasible; the implementation then selects the empty set, so the entire true demand is charged at the shortfall penalty. No such case occurs at relative errors up to $0.2$, but these cases account for a substantial part of the demand curve at larger ones, so its upper range partly reflects this convention. When both curves are recomputed on the same retained instances, i.e., those whose perturbed demand is feasible at the given level, with the perfect-information cost averaged over those instances as well, the demand curve remains more than two orders of magnitude above the cost curve at every nonzero level.

\paragraph{Shortest path and knapsack.} Features are drawn from $\mathcal{N}(0,I)$ and mapped to edge costs or item values by a fixed Bernoulli matrix and a degree-four polynomial. The knapsack item weights are drawn in $[3,8]$ with per-constraint capacity equal to half the total weight, and both tasks apply multiplicative cost noise of half-width $0.5$ in training, over ten seeds. Historical MSE is computed on held-out draws from the source distribution, and the target draws shift the mean of every feature by one standard deviation.

\paragraph{Synthetic covering and newsvendor.} In synthetic covering, demand is a saturating function of one feature plus noise, and the two tracks use the solvers of the six-unit fleet of Appendix~\ref{app:protocol}. Demand labels are clipped to the fleet range of $[0,120]$ MW. The informative feature has mean $-0.6$ and standard deviation $0.8$ in the source, and its mean is raised by $2.0$ in the target. Under that shift, the mean signed demand error is negative only for OLS ($-1.6$) and ridge ($-3.2$), and lies between $7.8$ and $11.9$ for the other three candidates. The newsvendor orders the predicted demand, with underage cost $2$ and overage cost $1$, on the California housing, diabetes and wine-quality regression datasets. The candidates are trained on the $60\%$ of records with the lowest target value and evaluated on the remainder, so the split is defined by the outcome rather than by the covariates. It uses ten seeds for each dataset.

\paragraph{Learned-surface tasks.} These two tasks are a supplementary illustration: they show that MSE and regret can also disagree when no parameter is predicted, and no result in the main text relies on them. In synthetic regression and structured pricing, the candidates learn the objective as a function of the decision itself, and the decision minimizes the learned surface over a box. There is no predicted parameter and hence no error $\delta$ in the sense of Section~\ref{sec:regret}, so these tasks lie outside Propositions~\ref{prop:regimes} and~\ref{prop:select}. The decision does not depend on the inputs on which MSE is measured, and shifting those inputs changes only the MSE while the decisions and their regret remain fixed. The pool has seven candidates: an MLP, an Input-Convex Neural Network (ICNN) \citep{amos2017icnn}, three structure-preserving networks, a random forest and gradient-boosted trees (HGBT). Over three landscapes (convex, almost convex, nonconvex) and ten seeds each, the MSE on in-distribution inputs gives $\rho = 0.02$ with a regret gap of $20\%$ on synthetic regression, and $\rho = 0.30$ with $21\%$ on structured pricing. Measuring MSE on inputs translated by one standard deviation gives $\rho = -0.30$ with $133\%$, and $\rho = 0.15$ with $71\%$, respectively.
 Several candidates often attain the same regret (on average, $4.2$ of the seven tie for the lowest on synthetic regression), so $\rho$ is computed with average ranks for ties and should be read alongside the regret gap. Table~\ref{tab:f-controlled} gives the per-model values on the translated inputs.

\begin{table}[!ht]
\centering
\small
\caption{Learned-surface tasks: MSE on inputs translated by one standard deviation, and decision regret, mean (std) over three landscapes and ten seeds. The regret does not depend on the translation. The tree baselines have MSE several times that of the networks with comparable regret; conversely, the ICNN attains the second-lowest MSE on synthetic regression and the highest regret.}
\label{tab:f-controlled}
\setlength{\tabcolsep}{5pt}
\begin{tabular}{@{}lcccc@{}}
\toprule
 & \multicolumn{2}{c}{\textbf{Synthetic regression}} & \multicolumn{2}{c}{\textbf{Structured pricing}} \\
\cmidrule(lr){2-3}\cmidrule(lr){4-5}
\textbf{Model} & MSE & Regret & MSE & Regret \\
\midrule
MLP & 17.36 (13.02) & 0.08 (0.19) & 9.52 (9.91) & 0.04 (0.06) \\
ICNN & 10.07 (9.06) & 1.39 (1.03) & 13.11 (22.63) & 0.17 (0.37) \\
SoftConvex & 18.80 (12.26) & 0.47 (1.00) & 18.27 (22.93) & 0.22 (0.41) \\
ArgminStable & 28.29 (20.80) & 0.36 (0.99) & 14.06 (15.29) & 0.20 (0.35) \\
MinConsistent & 8.51 (7.61) & 0.29 (0.51) & 9.84 (10.06) & 0.21 (0.32) \\
RandomForest & 151.22 (85.95) & 0.13 (0.27) & 54.60 (49.89) & 0.35 (0.53) \\
HGBT & 127.42 (75.40) & 0.08 (0.20) & 48.94 (45.72) & 0.23 (0.39) \\
\bottomrule
\end{tabular}
\end{table}

\section{Shifted-Validation Selection}\label{app:shifted}

Shifted validation selects the candidate with the lowest decision regret on a finite labeled sample from the target distribution, separate from the test instances. It is the historical-regret rule applied to target data, and it requires target outcomes that are usually unavailable at selection time, so we treat it as a labeled reference rather than a deployable selector. It differs from the best candidate in hindsight, which is chosen on the test set itself: a finite selection sample, or a selection period that differs from the test period, can lead it to a different candidate.

\paragraph{Result.} On the matched splits of Table~\ref{tab:matched}, shifted validation selects the hindsight-best candidate in $28$ of $30$ covering-MILP seeds (mean regret $19.05$ against $18.92$) and coincides with it on NYC. On energy, however, it does not reliably improve on MSE ($947.91$ against $948.58$) and remains above the hindsight-best candidate ($920.54$).

\paragraph{Relation to the world model.} The world-model selector targets the same risk as shifted validation, with pseudo-labels in place of target labels. It reads labeled source data, on which the regressor is fitted, and unlabeled deployment covariates, but a stable conditional distribution does not by itself make its scores accurate (Section~\ref{sec:selection}). Shifted validation is not an upper bound on its regret, since in a given seed either rule can select the better candidate, and the two scores may differ even with many deployment covariates. Under recourse costs the point pseudo-labels can carry the candidate-dependent Jensen bias of Appendix~\ref{app:proofs}, which a larger sample of covariates does not remove, and under concept drift source-trained pseudo-labels can be biased for the target conditional mean, whereas shifted validation reads target outcomes directly. The following condition is sufficient for agreement: both rules select the same candidate if their scores approximate a common population risk $J_m$ that has a unique minimizer, and if the uniform score error of each is below half of the gap between the best and the second-best risk. By the argument of Section~\ref{sec:selection}, each rule then selects that minimizer. On the covering MILP, shifted validation attains mean regret $19.05$ against $27.71$ for the world model (Table~\ref{tab:matched}).

\section{Forecast Averaging}\label{app:ensemble}

A distinct response to selection risk is to avoid selecting a single candidate and to deploy the average of the pool. The predictions of the five candidates are averaged into a single parameter estimate before the solver is called,
\[
\hat{\theta}_{\text{ensemble}}(x) = \frac{1}{|\mathcal{M}|} \sum_{m \in \mathcal{M}} \hat{\theta}_m(x),
\]
so the average is taken over predictions rather than over decisions, and the solver runs once per instance. When regret is convex in $\hat{\theta}$, as on the continuous constraint tracks under Proposition~\ref{prop:regimes}(3) (for the grid interpolant as well as for the analytic dispatch value function), Jensen's inequality gives an ensemble regret no larger than the mean regret of the pool. That is, the ensemble is never inferior, in expectation, to a uniform draw from the pool. The comparison uses the same forecasts on both sides: each candidate's prediction is clipped to the feasible range individually, its own regret is computed from that clipped value, and the ensemble averages the same values. The average of feasible forecasts is itself feasible, so no further clipping is applied. This guarantee holds only to second order in Regime 1 and not at all for vertex, MILP or Sinkhorn decisions, and it does not imply that the ensemble improves on the best single candidate. In Table~\ref{tab:matched} the ensemble improves on the hindsight-best candidate on energy ($828.25$ against $920.54$) but not on the covering MILP ($25.79$ against $18.92$) or on NYC ($17.303$ against $16.363$).

\section{Models, Solvers, and Splits}\label{app:protocol}

\paragraph{Candidates.} On the covering MILP, the energy fleet and NYC, the pool contains OLS, ridge regression with penalty $10$, and three MLPs: one with a hidden layer of width $16$ (MLP-S), one with two hidden layers of width $128$ (MLP-L), and one with a hidden layer of width $64$ and weight penalty $1.0$ (MLP-Reg). Shortest path, knapsack and the newsvendor use a pool of the same five types. Synthetic covering uses OLS, ridge, a cubic polynomial ridge regression, and two MLPs. Every candidate is fit using squared-error objectives with the stated regularization.

\paragraph{World model.} The world model is scikit-learn's \texttt{HistGradientBoostingRegressor} with $300$ iterations, other settings at their defaults and \texttt{random\_state}$=0$, trained on source data only. Its class was not ablated. Scoring costs one solve per candidate per deployment instance, the same as historical regret, plus one model fit; it runs offline and parallelizes across candidates and instances.

\paragraph{Energy.} The \textit{elec2} series is split by time. Candidates are trained on the first $40\%$ and historical validation MSE is computed on the next $10\%$, which is held out from training. The diagnostics of Table~\ref{tab:master} evaluate regret on the remaining $50\%$. The matched comparison divides that half into a selection period ($50$--$75\%$), whose labels no deployable rule reads, and a test period ($75$--$100\%$). The dataset reports demand normalized to $[0,1]$; we multiply it by $100$ MW, so realized demand lies in $[0,100]$, inside the fleet range of $[0,120]$ MW, and needs no truncation. Only forecasts are clipped to that range. The fleet has six units with capacities $(10,15,20,25,25,25)$ MW, $120$ MW in total. In the economic dispatch, unit $i$ incurs the cost $0.6\,g_i^2 + b_i g_i$ for output $g_i$, with linear coefficients $b = (10,20,30,40,55,75)$ per MWh, so the marginal cost lies in $[10,105]$. The penalties are $p_u = 250$ for shortfall and $p_o = 5$ for surplus, which satisfy the nonnegativity condition of Proposition~\ref{prop:regimes}(3).
 Unit commitment is a single-period program with the same linear coefficients, no quadratic term and startup costs $(100,150,200,300,400,600)$, solved with Gurobi. Its realized cost charges startup, merit-order generation and shortfall at $p_u$. Its benchmark is the minimum of the same realized cost over all $64$ commitments, so its regret is nonnegative by construction. Commitments and their realized costs are tabulated on the $0.25$ MW demand grid of Appendix~\ref{app:proofs}, with predicted and realized demand both rounded up to the next grid point.

\paragraph{NYC.} The $570{,}118$ green-taxi records of December $2016$ are ordered by time, and the candidates and the world model are trained on the first $40\%$ of trips. Three labeled sources are then used. The \emph{held-out trips} are $20{,}000$ random trips from the next $10\%$, disjoint from training, and give the validation MSE of Table~\ref{tab:matched}. The \emph{source-period medians} are median travel times per origin-destination pair over the first $50\%$ of the records, training trips included. They give the historical MSE of Table~\ref{tab:master} and, in Table~\ref{tab:matched}, the source-median MSE, historical regret and IWCV. The \emph{target-period medians} cover the last $50\%$, which no model was trained on. Across common zone pairs, the medians drift by $1.88$ minutes ($9.4\%$) in the median.

Each of the $61$ instances is a choice of eight origins and eight destinations among the $30$ busiest zones, and its true cost matrix is read from one of the two tables of medians. The predicted matrix has one model prediction per cell, evaluated at aggregated covariates. It is not an aggregate of trip-level predictions. The covariates are the origin and destination zones, the median fare of the pair in the corresponding period, and values common to all cells (one passenger, hour $18$, Wednesday). Each zone is encoded by its mean training travel time. Predictions are clipped to $[1,120]$ minutes. The matched comparison uses the target-period matrices of $30$ instances for selection and of the other $31$ for evaluation. The source-period scores use all $61$. No instance appears in both groups, but the groups share origin-destination pairs. Of the $673$ pairs in the evaluation instances, $604$ also occur in the selection instances. They account for $92\%$ of the evaluation matrix cells and carry identical medians, computed from the same trips. The target-period median fares come from those trips as well. The rules that read deployment covariates therefore use no travel-time labels, but they do use a covariate specific to that period.

The Sinkhorn plan uses unit marginals over the eight origins and the eight destinations, the elementwise kernel $\exp(-C/\lambda)$ with $\lambda = 0.15\,\operatorname{median}(C)$ for the matrix $C$ passed to the solver, and $300$ scaling updates without a convergence test. We did not check the marginal residuals, so these are fixed-iteration plans rather than verified optima of the entropy-regularized problem. Regret is measured against the optimal unregularized assignment under the true matrix. As a reference value, the plan computed from the true matrix itself incurs a regret of $11.9$, both over all $61$ target-period instances and over the $31$ evaluation instances. This value is not a lower bound for plans computed from other matrices. The tables do not subtract it. Doing so would leave the rankings, the rank correlations and the gap-closure percentages unchanged, but not the normalized regret gap, whose denominator is the pool-mean regret.

\paragraph{A larger energy fleet.} We also evaluated a $10$-generator fleet over a $24$-hour horizon, whose commitment program includes startup costs, minimum up-times, ramp limits and minimum output levels. Models are trained on the first half of the days and evaluated on $35$ days of the second half, with three seeds. Only target-period MSE is available, so this is a diagnostic in the sense of Section~\ref{sec:design}. It gives $\rho = -0.43$ with a regret gap of $34\%$ on dispatch, and $\rho = -0.60$ with $60\%$ on commitment, averaged over per-seed values (Table~\ref{tab:f-large}). The spread is large: the per-seed gaps are $0\%$, $54\%$ and $49\%$ for dispatch and $0\%$, $86\%$ and $95\%$ for commitment. Since these results concern a different fleet, horizon and split from the main energy experiments, they should not be combined with Tables~\ref{tab:master} and~\ref{tab:matched}.

\begin{table}[!ht]
\centering\small
\caption{Ten-generator, $24$-hour energy fleet: target-period MSE and decision regret, mean (std) over three seeds. OLS and ridge are deterministic given the split.}
\label{tab:f-large}
\begin{tabular}{@{}lccc@{}}
\toprule
\textbf{Model} & MSE & Dispatch regret & Commitment regret \\
\midrule
OLS & 123.35 (0.00) & 22348.52 (0.00) & 3050.92 (0.00) \\
Ridge & 123.28 (0.00) & 22338.14 (0.00) & 3050.92 (0.00) \\
MLP-S & 5079.92 (8013.95) & 21288.55 (611.13) & 2147.44 (404.81) \\
MLP-L & 319.67 (229.11) & 12558.98 (493.21) & 906.42 (67.55) \\
MLP-Reg & 144.41 (19.72) & 17458.03 (388.70) & 2462.97 (197.59) \\
\bottomrule
\end{tabular}
\end{table}

\section{Per-Model and Per-Seed Results}\label{app:permodel}

Table~\ref{tab:f-wmseed} gives the per-seed world-model selection outcome on the covering MILP, and Table~\ref{tab:f-real} reports per-model results on the two real domains. Entries of the latter are mean (standard deviation) over five seeds.

\begin{table}[!ht]
\centering\small
\caption{Per-seed world-model selection on the covering MILP (constraint FEP), $30$ seeds. WM: world model. Each
entry is the realized test decision regret of the model chosen by validation MSE, by the world model,
and by the best candidate in hindsight. The world model selects a lower-regret model than MSE
in $29$ of $30$ seeds (one entry per seed); means are $89.7$ (MSE), $27.7$ (world model) and $18.9$ (best candidate in hindsight); the world model selects the hindsight-best candidate in $21$ of the $30$ seeds. For each seed the lower of the two regrets is shown in bold. On seeds $14$ and $16$, the largest misses, scoring with pseudo-labels equal to the true conditional mean selects the hindsight-best candidate (regret $18.5$ and $16.7$), so these misses do not occur when the fitted mean is replaced by the true one.}
\label{tab:f-wmseed}
\setlength{\tabcolsep}{5pt}
\begin{tabular}{@{}rrrr@{\hspace{2.2em}}rrrr@{}}
\toprule
Seed & MSE-pick & WM-pick & Best & Seed & MSE-pick & WM-pick & Best \\
\midrule
0 & 82.1 & \textbf{31.7} & 19.5 & 15 & 44.7 & \textbf{16.7} & 16.7 \\
1 & 99.5 & \textbf{42.0} & 20.4 & 16 & 86.6 & \textbf{72.1} & 16.7 \\
2 & 73.8 & \textbf{16.6} & 16.6 & 17 & 106.1 & \textbf{18.7} & 18.7 \\
3 & 103.5 & \textbf{57.7} & 18.9 & 18 & 106.1 & \textbf{17.6} & 17.6 \\
4 & 91.4 & \textbf{18.4} & 18.4 & 19 & 64.1 & \textbf{17.0} & 17.0 \\
5 & 122.0 & \textbf{35.1} & 20.2 & 20 & 95.5 & \textbf{17.8} & 17.8 \\
6 & 98.7 & \textbf{20.7} & 20.7 & 21 & 86.2 & \textbf{18.2} & 18.2 \\
7 & 43.4 & \textbf{15.9} & 15.9 & 22 & 102.0 & \textbf{55.7} & 24.8 \\
8 & 90.0 & \textbf{22.7} & 22.7 & 23 & 108.9 & \textbf{39.1} & 22.1 \\
9 & 116.7 & \textbf{25.5} & 24.0 & 24 & 81.5 & \textbf{16.2} & 16.2 \\
10 & 107.2 & \textbf{18.0} & 18.0 & 25 & 71.5 & \textbf{21.2} & 21.2 \\
11 & 88.2 & \textbf{16.1} & 16.1 & 26 & 126.7 & \textbf{23.3} & 23.3 \\
12 & 99.0 & \textbf{19.4} & 19.4 & 27 & 79.9 & \textbf{18.6} & 18.6 \\
13 & 31.0 & \textbf{15.7} & 15.7 & 28 & 100.1 & \textbf{17.8} & 17.8 \\
14 & \textbf{89.1} & 89.9 & 18.5 & 29 & 94.8 & \textbf{16.1} & 16.1 \\
\bottomrule
\end{tabular}
\end{table}

\begin{table}[!t]
\centering\small
\caption{Real domains under temporal drift: per-model MSE on historical and target-period labels (on NYC, source-period medians that include training trips, and target-period medians), and target-period decision regret, mean (std) over five seeds. OLS and ridge are deterministic given the split. The energy rows use the six-unit fleet.}
\label{tab:f-real}
\setlength{\tabcolsep}{5pt}
\begin{tabular}{@{}llcccc@{}}
\toprule
\textbf{Domain} & \textbf{Model} & Historical MSE & Target MSE & Cont.\ regret & Comb.\ regret \\
\midrule
\multirow{5}{*}{Energy} & OLS & 200.7 (0.0) & 125.4 (0.0) & 1371.3 (0.0) & 425.5 (0.0) \\
  & Ridge & 201.1 (0.0) & 125.5 (0.0) & 1372.8 (0.0) & 425.8 (0.0) \\
  & MLP-S & 356.9 (137.1) & 326.7 (139.3) & 1651.1 (591.6) & 636.6 (457.4) \\
  & MLP-L & 193.1 (55.0) & 174.5 (15.9) & 1219.1 (309.8) & 405.2 (177.8) \\
  & MLP-Reg & 193.1 (56.1) & 168.9 (28.5) & 1281.5 (368.4) & 434.7 (208.4) \\
\midrule
\multirow{5}{*}{NYC} & OLS & 28.15 (0.00) & 22.33 (0.00) & 18.53 (0.00) & 7.24 (0.00) \\
  & Ridge & 28.15 (0.00) & 22.33 (0.00) & 18.53 (0.00) & 7.25 (0.00) \\
  & MLP-S & 43.81 (3.90) & 45.60 (4.38) & 17.36 (0.12) & 7.19 (0.56) \\
  & MLP-L & 69.03 (19.16) & 75.26 (22.92) & 16.63 (0.15) & 6.97 (0.51) \\
  & MLP-Reg & 52.36 (2.72) & 55.10 (3.14) & 17.20 (0.14) & 7.14 (0.34) \\
\bottomrule
\end{tabular}
\end{table}

\section{Controlled Concept Drift}\label{app:drift}
To probe the covariate-shift assumption, we inject concept drift into the covering MILP: on both the selection and test splits, the conditional mean of demand is shifted by $\kappa\cdot D_{\text{base}}\cdot(\operatorname{sat}(x^\top w_2) - \tfrac12)$, with $20$ seeds per level $\kappa$. Here $\operatorname{sat}$ and $D_{\text{base}}$ are the logistic function and the base demand of Appendix~\ref{app:controlled}, and $w_2$ is a weight vector with entries uniform on $[-1,1]$, drawn once, separately from $w_D$, and held fixed. The \emph{stability ratio} has as its numerator the root mean squared error of the world model against the noisy demand labels of the drifted selection split, and as its denominator the same error on the held-out source instances. Table~\ref{tab:drift} reports the median of this ratio, the mean test regret of the MSE and world-model picks, and the gap closed by each rule.

\begin{table}[!ht]
\centering\small
\caption{Covering MILP under injected concept drift, $20$ seeds per level. Gap closed is relative to MSE selection ($0\%$) and the best candidate in hindsight ($100\%$); WM: world model; W/L counts strict wins and losses of the world model against MSE.}
\label{tab:drift}
\setlength{\tabcolsep}{4pt}
\begin{tabular}{@{}cccccccc@{}}
\toprule
$\kappa$ & Ratio & MSE regret & WM regret & Gap WM & Gap IWCV & Gap ensemble & WM W/L \\
\midrule
$0$   & $1.04$ & $87.2$  & $29.4$  & $84\%$ & $97\%$ & $91\%$ & 19/1 \\
$0.4$ & $1.11$ & $89.5$  & $30.8$  & $84\%$ & $97\%$ & $88\%$ & 20/0 \\
$0.8$ & $1.29$ & $102.1$ & $36.9$  & $82\%$ & $98\%$ & $81\%$ & 20/0 \\
$1.6$ & $1.73$ & $143.3$ & $59.5$  & $74\%$ & $96\%$ & $66\%$ & 19/1 \\
$3.2$ & $2.65$ & $214.5$ & $106.7$ & $64\%$ & $92\%$ & $50\%$ & 19/1 \\
\bottomrule
\end{tabular}
\end{table}

Under this drift family, the world-model selector degrades gradually rather than collapsing. The drift moves all candidates in a similar direction, so it is a mild test; drift that reverses the candidates' ranking was not tested. The stability ratio rises with $\kappa$. We compare it with the excess regret of the selector, i.e., the test regret of the world-model pick minus that of the best candidate in hindsight. Their Spearman correlation is $0.51$ when runs are pooled over seven drift levels (the five in Table~\ref{tab:drift} together with $\kappa = 0.1$ and $0.2$), which mainly reflects differences between levels. Within-level correlations were weak in these runs (at most $0.11$).
A ratio near one therefore does not certify a stable $p(y\mid x)$, and computing it requires deployment outcomes that the selector does not use. In the main experiments the ratio is $1.0$ on the covering MILP, $0.8$ on energy and $1.1$ on NYC.

\FloatBarrier
\section{Matched-Split Protocol}\label{app:matched}
Every rule in Table~\ref{tab:matched} uses identical datasets, splits, seeds, candidate pools and evaluation. On the covering MILP, the comparison reproduces the MSE-pick and world-model-pick regrets of Table~\ref{tab:f-wmseed} exactly on all $30$ seeds. The uniform draw from the pool is reported as its expectation, the pool-mean regret. On NYC, MLP regrets differ between runs in the second or third significant digit, which we attribute to training nondeterminism; the selected models are identical.

IWCV weights the historical regret by a density ratio estimated with a logistic-regression domain classifier between source and target covariates. On NYC, the classifier reads four summaries per instance: the mean and the standard deviation of the median fares over the $64$ cells, and the means of the origin and of the destination zone identifiers.
The weights are renormalized, after clipping at their $99$th percentile on the covering MILP and on energy, and without clipping on NYC. On the covering MILP, the median effective sample size, a diagnostic of how concentrated the estimated weights are, is $18$ of $400$ source-validation instances over the $30$ seeds of Table~\ref{tab:matched} and $19$ over $100$ seeds. Extending this task to $100$ seeds gives the same picture: historical regret closes $19\%$ of the gap, the world model $88\%$, IWCV $93\%$ and the ensemble $90\%$.

The comparison with always deploying MLP-Reg is retrospective. We identified the architecture from the per-candidate test regrets of the $30$ seeds, where it is best in $27$ and averages $19.15$, against $24.16$ for MLP-S, $56.60$ for MLP-L, $94.03$ for ridge and $94.70$ for OLS. Its validation MSE averages $373$ over the same seeds, against $328$ for both ridge and OLS. It is never the lowest-MSE candidate, and the five-seed diagnostic of Table~\ref{tab:pair} favored MLP-L instead. Over the $100$ seeds it averages $19.42$, against $18.94$ for the best candidate in hindsight.

Deploying the world model directly on NYC closes $87\%$ of the gap left by MSE on the target selection instances, against $100\%$ for the candidate it selects; raw-trip validation MSE already selects that candidate.

\paragraph{Earlier unmatched observations.} The following checks are preliminary and exploratory. They predate the matched-split protocol and use earlier, unmatched splits, so their values are not comparable with one another or with Table~\ref{tab:matched}. We report them for completeness, and no conclusion of the paper rests on them. All are percentages of the gap between the MSE pick and the best candidate in hindsight, where MSE on NYC is computed on source-period medians. A $Q$-weighted error closed $0\%$ on energy dispatch and on NYC Sinkhorn. A pinball loss, whose quantile is set by the shortfall and surplus costs, closed $43\%$ on the covering MILP but $-61\%$ on energy dispatch, and the mean of the worst $20\%$ of per-instance regrets (CVaR) closed $0\%$ and $-192\%$, respectively. The $\text{SPO}^+$ loss, read as a selection score, closed $89\%$ on NYC matching but $-27\%$ on shortest path and $-15\%$ on knapsack. These runs use $30$ seeds, except for $5$ on NYC and for CVaR on energy.

\FloatBarrier

\end{document}